\documentclass[letterpaper]{article} 
\usepackage{aaai2027}  
\usepackage[hyphens]{url}  
\usepackage{graphicx} 
\usepackage{natbib}  
\usepackage{caption} 
\usepackage{algorithm}
\usepackage{algorithmic}
\usepackage{amsmath}
\usepackage{amssymb}
\usepackage{multirow}
\usepackage{subcaption}
\usepackage{newfloat}
\usepackage{listings}
\DeclareCaptionStyle{ruled}{labelfont=normalfont,labelsep=colon,strut=off} 
\floatstyle{ruled}
\newfloat{listing}{tb}{lst}{}
\floatname{listing}{Listing}

\usepackage{booktabs}

\title{Stand Alone, Improve Together: Distributed Error-Aware Collaborative Inference for Edge Large Language Models}
\author{
    Feiye Ye\textsuperscript{\rm 1},
    Ningning Ding\textsuperscript{\rm 1,\rm 2}\corresponding
}
\affiliations{
    \textsuperscript{\rm 1} The Hong Kong University of Science and Technology (Guangzhou), Guangzhou, China\\
    \textsuperscript{\rm 2}State Key Laboratory of Internet of Things for Smart City (University of Macau), University of Macau, Macao, China\\
    fye911@connect.hkust-gz.edu.cn,
    ningningding@hkust-gz.edu.cn
}

\begin{document}

\maketitle

\begin{abstract}
Large language models are increasingly expected to run on edge and personal devices, where low-bit quantization enables local inference under constrained resource budgets. However, aggressive quantization degrades accuracy, and recovering this loss often places extra compensation computation back on the same constrained device. Collaborative inference with external devices offers a promising auxiliary path, but existing methods typically split the critical forward path or keep quantization-error recovery on the constrained device. To address such blocking and overhead limitations, we propose Distributed Error-Aware Collaborative Inference (DEAC), a collaborative inference framework that derives asynchronous auxiliary compensation from quantization errors to recover accuracy. The main device runs the quantized model without waiting, while auxiliary devices compute correction signals for later-layer injection. Concretely, DEAC builds first-order MLP corrections from quantization errors, selects layers with large error impact under auxiliary resource budgets, and learns cross-layer mappings that adapt asynchronous corrections to later injection points. Experiments on low-bit quantized language models show that DEAC reduces perplexity by $33.9\%$ on WikiText-2 and $34.6\%$ on C4, and improves average zero-shot accuracy by $6.49\%$ over raw quantized models.
\end{abstract}

\section{Introduction}
Large language models (LLMs) are increasingly expected to move beyond cloud-only serving and support inference on edge and personal devices. 
Local inference can enable low-latency interaction, reduce dependence on remote servers, and better preserve user data locality~\cite{tian2026diaa, zhan2026prism}.
However, edge-side LLM inference is limited by a persistent mismatch between the resource demands of LLMs and the memory and computation budgets of local devices~\cite{lu-etal-2025-demystifying}. 
Existing studies have therefore explored both collaborative execution and model compression for efficient local inference.

Collaborative execution addresses edge-side LLM deployment through multi-device cooperation. By partitioning layers, offloading operators, or exchanging intermediate representations~\cite{Liao2024ParallelSFL,Zhang2025SplitFineTuning,Yang2025FedMobiLLM}, these systems reduce the burden on any single device and enable larger models to run under limited local resources.
However, these methods usually split the forward computation itself across devices~\cite{Zhang2025EdgeShard}, so later layers or operators may have to wait for intermediate results computed elsewhere. As a result, the main device cannot complete the model forward pass by itself~\cite{Li2025MobiLLM}, and inference becomes dependent on the availability of external devices and the quality of communication.

\begin{figure}[t]
\centering
\includegraphics[width=\linewidth]{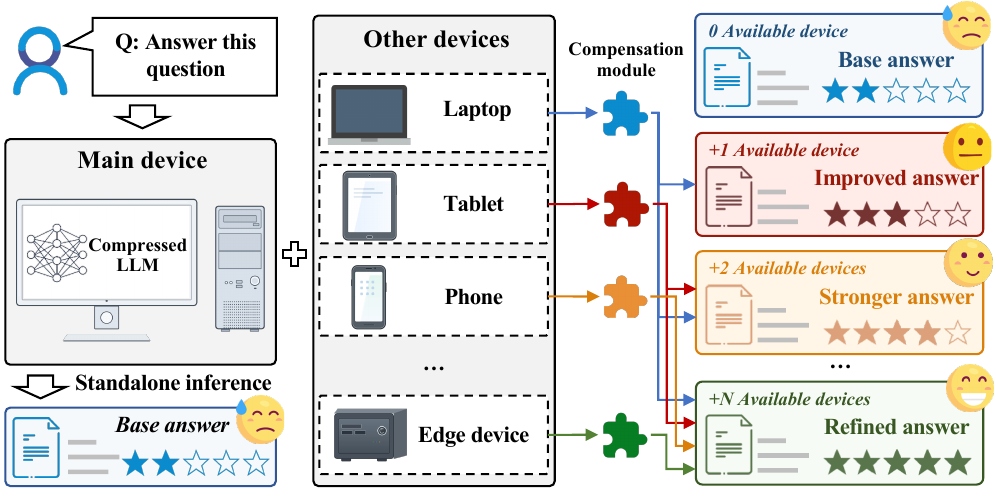}
\caption{Collaborative inference scenario for edge LLMs.}
\label{fig:scenario}
\end{figure}

Model compression offers another approach to local LLM inference. Low-bit quantization represents model parameters using only a few bits, substantially reducing storage and computational costs at the expense of accuracy~\cite{zhao-etal-2025-ptq1}. Since quantization errors affect layers unevenly, compensation should focus on the errors that most disrupt hidden representations and downstream predictions~\cite{chang-etal-2025-inputs}. Quantization Error Compensation (QEC) methods recover part of this loss by adding reconstruction terms, adapters, or lightweight correction modules to the quantized model~\cite{Lee2025RILQ,Zhang2025QERA,Fu2025QwT}. Yet the recovery cost is still typically paid on the same resource-constrained device that hosts the compressed model. Thus, stronger compensation can erode the efficiency benefit gained from compression.

The above limitations motivate a framework that combines execution on external devices with quantization-error recovery. Such a framework should leverage external resources for accuracy recovery without placing them on the main forward path. To this end, we aim to design an error-aware auxiliary compensation approach for low-bit LLM inference, where the quantized model continues inference on the main device without waiting, while external devices serve as auxiliary devices for compensation by computing asynchronous corrections from quantization errors.
This design decouples accuracy recovery from the quantized forward path and shifts compensation overhead away from the main device. Figure~\ref{fig:scenario} illustrates this inference scenario.

However, realizing this framework requires addressing two challenges. First, corrections computed on auxiliary devices may arrive after their source layers have already been executed. They must therefore remain effective when injected into later representations. Second, quantization errors vary across layers, branches, and intermediate representations, making uniform compensation inefficient when auxiliary computation is limited. The framework must therefore decide which errors should receive external compensation. Indiscriminate compensation may waste auxiliary computation and weaken the efficiency gains of compression.

To address these challenges, we propose Distributed Error-Aware Collaborative Inference (DEAC), an error-aware auxiliary compensation framework for low-bit quantized LLMs. DEAC converts weight quantization into explicit correction signals and constructs compact first-order MLP compensation, with optional attention-side refinement when resources allow. It further selects layers that benefit most from compensation under limited auxiliary resources. To overcome auxiliary computation and communication latency, DEAC enables asynchronous correction injection and learns cross-layer mappings that adapt correction to later injection points without blocking the main forward pass.
Our contributions are summarized as follows:
\begin{itemize}
    \item \textbf{Error-aware collaborative inference framework.} We propose \emph{Distributed Error-Aware Collaborative Inference} (DEAC), an auxiliary quantization-error compensation algorithm for low-bit LLM inference, where the main device keeps a standalone quantized forward path and auxiliary resources provide asynchronous corrections.

    \item \textbf{Lightweight and asynchronous compensation.} We derive compact first-order MLP corrections from weight quantization errors and introduce cross-layer correction mapping to preserve their utility under asynchronous injection at later layers.
    
    \item \textbf{Evaluation.} We evaluate DEAC across diverse low-bit LLM settings, showing consistent gains over uncompensated quantized models and compensation baselines, together with storage, computation, and locally simulated communication analyses.
\end{itemize}

\section{Related Work}

Low-bit quantization reduces the memory footprint and inference cost of LLMs, making it a key technique for local inference under limited memory and computation budgets. Existing post-training quantization methods improve the quantized backbone through layer-wise error compensation, activation-aware scaling, learned transformations, weight-space reshaping, or optimized rounding~\cite{Frantar2023GPTQ,Lin2024AWQ,Shao2024OmniQuant,Tseng2024QuIPSharp,Cheng2025SignRoundV2,Zhang2025LeanQuant}. These methods focus on producing a stronger compressed model, whereas DEAC studies how the remaining quantization errors can be converted into external correction signals.

Another line of work uses external resources for LLM adaptation, serving, or partitioned execution~\cite{10.24963/ijcai.2026/673}. FederatedScope-LLM and MobiLLM exploit client-server resources for fine-tuning or side-tuning~\cite{Kuang2024FederatedScopeLLM,Li2025MobiLLM,Wen_Zhang_Yang_Ding_2026}, while Splitwise, Edge-LLM, and EdgeShard distribute inference stages, cached features, or model shards across devices~\cite{Patel2024Splitwise,Cai2024EdgeLLM,Zhang2025EdgeShard}. These systems make external resources part of the serving path, so device unavailability or network fluctuation can block model execution. In contrast, DEAC runs the quantized model independently on the main device and receives block-level corrections from available auxiliary devices.

QEC recovers low-bit models by adding correction parameters or computations after quantization. QLoRA and LoftQ attach LoRA adapters to quantized weights, with LoftQ initializing adapters from quantization residuals~\cite{Dettmers2023QLoRA,Li2024LoftQ}. QwT, QERA, and RILQ further improve inference-time or low-bit recovery through lightweight transformations, low-rank reconstruction, or model-level discrepancy optimization~\cite{Fu2025QwT,Zhang2025QERA,Lee2025RILQ}. These methods integrate correction into the quantized model or its internal layers, so the extra storage and computation remain on the device running the compressed model. DEAC instead computes block-level corrections externally from fixed quantization errors and injects them asynchronously at later layers, separating error recovery from mandatory model execution.

\section{Methodology}

\subsection{Overview}

\begin{figure*}[t]
\centering
\includegraphics[width=\textwidth]{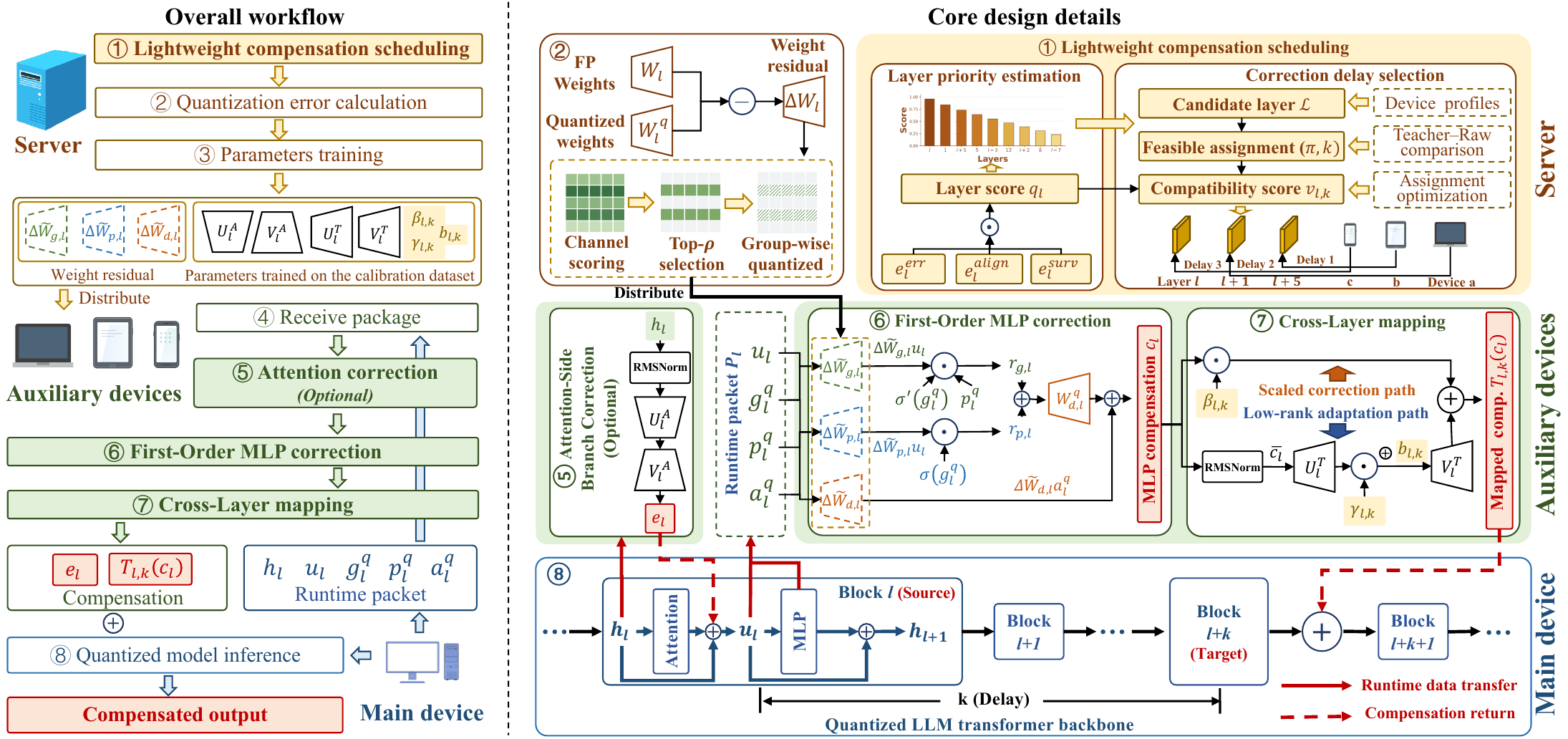}
\caption{Overview of DEAC. The left part shows the offline preparation and online collaborative correction flow, while the right part details the core method components, including lightweight compensation scheduling, optional attention-side correction, first-order MLP correction, and cross-layer mapping for delayed injection.}
\label{fig:framework}
\end{figure*}

We target an edge inference scenario with a resource-constrained main device $d_0$ and $N$ auxiliary devices $\mathcal{D}=\{d_i\}_{i=1}^{N}$ with heterogeneous computation and communication capabilities. The main device runs a compact quantized model $F_q$ independently, while auxiliary devices are used opportunistically to bring its output quality closer to that of the full-precision model $F$ during inference.
DEAC provides lightweight compensation for later injection while preserving the original internal data flow of the main quantized model. Figure~\ref{fig:framework} summarizes the offline preparation and online correction flow of DEAC.

Before inference, the central server uses calibration data and device profiles to choose compensated layers, assign each selected layer $l$ to an auxiliary device $\pi_l$, and determine its injection delay $k_l$. It scores layer priorities, derives feasible delays from profiled computation and communication latency, and measures the retained compensation effect after each delay. Based on these quantities, the server selects the final layer-device-delay plan and prepares compressed weight residuals and optional attention-side correction parameters for the assigned devices.

During inference, the main device follows the quantized forward path as the primary execution process. For each scheduled layer $l$, it sends a compact runtime packet to the assigned auxiliary device, which computes a correction vector $c_l$ off the main path. Since this correction may take non-negligible computation and communication time, DEAC injects it after the scheduled delay $k_l$:
\begin{equation}
h_{l+k_l+1}
\leftarrow
h_{l+k_l+1}
+
T_{l,k_l}(c_l),
\end{equation}
where $T_{l,k_l}(\cdot)$ maps the delayed correction to the later injection point, and will be detailed in Section~\ref{sec:mapping}.

The following sections detail the three components of DEAC. Error-Aware Layer Compensation constructs $c_l$, Lightweight Compensation Scheduling selects the layer-device-delay plan, and Cross-Layer Correction Mapping learns $T_{l,k_l}(\cdot)$ for delayed injection.

\subsection{Error-Aware Layer Compensation}
This module constructs the layer correction used by DEAC. Our oracle analysis, detailed in Appendix~A.1, shows that the MLP branch explains most of the recoverable quantization degradation. We therefore focus the main correction on this branch and derive a first-order approximation from compressed weight residuals. An optional Attention-Side Branch Correction further reduces the input shift before the MLP.

\subsubsection{Residual Compression}
For a compensated layer $l$, DEAC constructs the MLP correction from the weight residuals of the gate, up, and down projections, denoted by $\Delta W_{g,l}$, $\Delta W_{p,l}$, and $\Delta W_{d,l}$. To reduce auxiliary storage and computation, the server first retains high-impact intermediate channels before dispatch.
On the calibration set $\mathcal{C}$, each channel $j$ is scored by its full-precision activation energy:
\begin{equation}
s_{l,j}
=
\mathbb{E}_{x\in\mathcal{C}}
\left[
\left(
\sigma(g_{l,j})p_{l,j}
\right)^2
\right],
\end{equation}
where $g_{l,j}$ and $p_{l,j}$ are full-precision gate and up activations. DEAC keeps the top-$\rho$ channels according to $s_{l,j}$ as $\mathcal{K}_l$, retains the corresponding rows of $\Delta W_{g,l}$ and $\Delta W_{p,l}$ and columns of $\Delta W_{d,l}$, and quantizes them using 3-bit or 4-bit group-wise residual quantization (RQ3/RQ4). The resulting compressed weight residuals $\widehat{\Delta W}_{g,l}$, $\widehat{\Delta W}_{p,l}$, and $\widehat{\Delta W}_{d,l}$, together with the corresponding columns of the quantized down-projection weight $W_{d,l}^{q}$, are dispatched to the assigned auxiliary device $d_{\pi_l}$ for first-order correction computation.

\subsubsection{First-Order MLP Correction}

During inference, the main device $d_0$ forms a compact runtime packet
$\mathcal{P}_l=\{u_l,g_l^q,p_l^q,a_l^q\}$, where $u_l$ is the MLP input, $g_l^q$ and $p_l^q$ are quantized gate and up outputs, and $a_l^q=\sigma(g_l^q)\odot p_l^q$. The packet is sent to $d_{\pi_l}$ without blocking the main forward path.

Using $\mathcal{P}_l$, the compressed weight residuals, and the quantized down projection $W_{d,l}^q$, the auxiliary device approximates the MLP output error by a first-order expansion around the quantized gate and up projections, omitting second-order interactions between $\Delta W_{g,l}$ and $\Delta W_{p,l}$:
\begin{equation}
\label{eq:first_order_mlp_correction}
\begin{aligned}
r_{g,l}
&=
\sigma'(g_l^q)\odot p_l^q\odot(\widehat{\Delta W}_{g,l}u_l), \\
r_{p,l}
&=
\sigma(g_l^q)\odot(\widehat{\Delta W}_{p,l}u_l), \\
c_l
&=
W_{d,l}^q(r_{g,l}+r_{p,l})
+
\widehat{\Delta W}_{d,l}a_l^q,
\end{aligned}
\end{equation}
where $r_{g,l}$ and $r_{p,l}$ are the gate-side and up-side activation-error terms, and $\widehat{\Delta W}_{d,l}a_l^q$ captures the correction contributed by the down-projection weight residual. The auxiliary device maps $c_l$ locally and sends $T_{l,k_l}(c_l)$ to the main device for injection at the scheduled~layer.

\subsubsection{Attention-Side Branch Correction}

Attention-Side Branch Correction is an optional synchronous branch that reduces the input shift before the MLP correction. Given the block input $h_l$, the assigned auxiliary device computes a low-rank input correction
\begin{equation}
e_l
=
A_l(h_l)
=
\gamma_l
V_l^{A} U_l^{A}
\operatorname{RMSNorm}(h_l),
\end{equation}
where $U_l^{A}\in\mathbb{R}^{r_A\times d}$ and $V_l^{A}\in\mathbb{R}^{d\times r_A}$ are low-rank correction factors, $r_A\ll d$ is the bottleneck dimension, and $\gamma_l$ is a scalar output scale.
The corrected MLP input is $\tilde{u}_l=u_l+e_l$, which is used by both the quantized MLP computation and the first-order MLP correction. The server trains $A_l(\cdot)$ offline with hidden-state matching, softened distribution matching, task supervision, and correction regularization, as detailed in Appendix~A.2. At inference time, this branch is used only when the synchronous latency budget allows. Otherwise, DEAC uses the delayed MLP correction alone.

\subsection{Lightweight Compensation Scheduling}

The scheduling module decides which layers to compensate and when to inject their corrections through two steps. First, it assigns each candidate layer a priority score $q_l$ based on quantization-error impact. Second, device and link profiles define feasible delays for each layer-device pair, and the scheduler selects the final schedule $\mathcal{S}=\{(l,\pi_l,k_l)\}$ using both layer priority and retained compensation effect after delay. Each entry assigns the compensation task for layer $l$ to auxiliary device $\pi_l$ and schedules the returned correction for injection after delay $k_l$.

\subsubsection{Layer Priority Estimation}

Layer priority estimation identifies which layers are worth assigning to auxiliary devices before module training. A useful layer should provide a sufficiently large quantization-induced correction, align with directions that influence downstream prediction, and preserve its effect through later quantized blocks. DEAC therefore scores each layer by correction magnitude, prediction alignment, and propagation survival.

For each candidate layer, the server computes the first-order correction $c_l(x)$ on calibration samples $x\in\mathcal{C}$. DEAC then evaluates three scores. \emph{(i) Correction magnitude score} measures the size of the quantization-induced correction:
\begin{equation}
e_l^{\mathrm{err}}
=
\left(
\mathbb{E}_{x\sim\mathcal{C}}
\frac{\|c_l(x)\|_2^2}{d}
\right)^{1/2},
\end{equation}
where $d$ is the hidden dimension.

\emph{(ii) Prediction alignment score} favors corrections that affect prediction-relevant directions. DEAC uses the gradient $\eta_l(x)$ of the next-token loss with respect to $h_{l+1}^{q}$:
\begin{equation}
e_l^{\mathrm{align}}
=
\mathbb{E}_{x\sim\mathcal{C}}
\left[
\frac{
\left|
\langle \eta_l(x), c_l(x)\rangle
\right|
}{
\|c_l(x)\|_2+\epsilon
}
\right].
\end{equation}
This term gives higher priority to corrections aligned with loss-sensitive directions.

\emph{(iii) Propagation survival score} estimates whether the correction remains effective after later quantized blocks:
\begin{equation}
e_l^{\mathrm{surv}}
=
\mathbb{E}_{x\sim\mathcal{C}}
\left[
\frac{
\|\tilde h_L^{(l)}-h_L^{q}\|_2
}{
\|c_l(x)\|_2+\epsilon
}
\right],
\end{equation}
where $\tilde h_L^{(l)}$ is obtained by adding $c_l(x)$ after block $l$ and forwarding through the remaining quantized blocks, while $h_L^q$ is the uncorrected hidden state.
The final priority score is
\begin{equation}
q_l
=
e_l^{\mathrm{err}}
\cdot
e_l^{\mathrm{align}}
\cdot
e_l^{\mathrm{surv}} .
\end{equation}
These estimators require one calibration forward pass, one backward pass, and lightweight paired probes, avoiding per-layer evaluation. Details are provided in Appendix~A.3.

\subsubsection{Correction Delay Selection}

After candidate layers are selected, the server determines the auxiliary device and injection delay for each compensation. The scheduling process must account for both the physical return latency of auxiliary compensation and the retained compensation effect after delayed injection. The goal is to allocate limited auxiliary compensation resources among layer-device-delay configurations that satisfy device and link constraints while maximizing the expected compensation benefit.

For a correction generated at layer $l$ and injected after $k$ subsequent blocks, the available time window is the main-device execution time from sending the runtime packet to reaching the injection point:
\begin{equation}
w_{l,k}
=
\tau_l^{\mathrm{post}}
+
\sum_{j=l+1}^{l+k}
\tau_j^{q},
\end{equation}
where $\tau_l^{\mathrm{post}}$ is the remaining main-device time after sending the runtime packet at layer $l$, and $\tau_j^{q}$ is the execution time of quantized block $j$.
A layer-device-delay choice is feasible when the auxiliary computation and communication time fit within this window:
\begin{equation}
\tau_l^{\mathrm{comp}}(d_{\pi_l})
+
\tau_l^{\mathrm{comm}}(d_0,d_{\pi_l})
\le
w_{l,k},
\end{equation}
where $\tau_l^{\mathrm{comp}}(d_{\pi_l})$ is the time for auxiliary device $d_{\pi_l}$ to compute the correction for layer $l$, and $\tau_l^{\mathrm{comm}}(d_0,d_{\pi_l})$ is the round-trip communication time between the main device and the assigned auxiliary device.
For each feasible delay, DEAC measures a compatibility score $v_{l,k}$ on calibration data by comparing the delayed correction direction with a target effect produced by a synchronous teacher path. A larger $v_{l,k}$ indicates that the correction remains more useful after $k$ intervening blocks. The target construction and score definition are provided in Appendix~A.4.

Given the layer priority $q_l$ and delay compatibility $v_{l,k}$, the server solves
\begin{equation}
\max_{\mathcal{S}}
\sum_{(l,\pi_l,k_l)\in\mathcal{S}}
q_l v_{l,k_l},
\end{equation}
under capacity constraints $|\{(l,\pi_l,k_l)\in\mathcal{S}:k_l=k\}|\le C_k$ and $k_l\in\mathcal{F}_l$, where $C_k$ is the number of auxiliary corrections that can return within delay $k$.
The server solves this assignment problem offline under these capacity limits, and the resulting schedule $\mathcal{S}$ is reused for all test samples without runtime search.

\begin{table*}[t]
\centering

\begingroup
\scriptsize
\setlength{\tabcolsep}{2.8pt}
\renewcommand{\arraystretch}{0.54}
\setlength{\aboverulesep}{0.04ex}
\setlength{\belowrulesep}{0.25ex}
\setlength{\cmidrulesep}{0.04ex}

\begin{tabular*}{\textwidth}{@{\extracolsep{\fill}}llllcccccccc@{}}
\toprule
\multirow{2}{*}{Model}
& \multirow{2}{*}{Setting}
& \multirow{2}{*}{Quantizer}
& \multirow{2}{*}{Method}
& \multicolumn{2}{c}{PPL $\downarrow$}
& \multicolumn{6}{c}{Accuracy (\%) $\uparrow$} \\
\cmidrule(lr){5-6}\cmidrule(lr){7-12}
& & & & WikiText-2 & C4 & WG & PIQA & HS & ARC-C & ARC-E & Avg. \\
\midrule
\multirow{5}{*}{LLaMA-2-7B} & FP & -- & Full
& 5.03 & 6.48 & 67.40 & 77.75 & 55.22 & 38.80 & 70.18 & 61.87 \\
\cmidrule(lr){2-12}
& \multirow{2}{*}{W2A16} & \multirow{2}{*}{OmniQuant} & Raw
& 8.93 & 13.58 & 54.70 & 66.43 & 39.25 & 25.08 & 48.60 & 46.81 \\
& & & DEAC
& 6.54 & 9.34 & 59.83 & 74.16 & 47.39 & 32.11 & 61.93 & 55.08 \\
\cmidrule(lr){2-12}
& \multirow{2}{*}{W3A16} & \multirow{2}{*}{OmniQuant} & Raw
& 6.32 & 8.76 & 64.40 & 74.86 & 48.76 & 32.78 & 66.32 & 57.42 \\
& & & DEAC
& 5.59 & 7.19 & 66.30 & 77.04 & 52.39 & 35.45 & 66.84 & 59.60 \\
\midrule
\multirow{3}{*}{LLaMA-3-8B} & FP & -- & Full
& 5.52 & 8.17 & 73.09 & 79.65 & 59.15 & 48.83 & 80.35 & 68.21 \\
\cmidrule(lr){2-12}
& \multirow{2}{*}{W2A16} & \multirow{2}{*}{OmniQuant} & Raw
& 57.93 & 58.89 & 52.01 & 61.86 & 33.16 & 19.40 & 42.46 & 41.78 \\
& & & DEAC
& 12.82 & 17.85 & 58.64 & 72.09 & 44.36 & 30.77 & 67.72 & 54.72 \\
\midrule
\multirow{3}{*}{Qwen2.5-14B} & FP & -- & Full
& 4.70 & 9.98 & 71.19 & 80.96 & 62.11 & 51.84 & 81.40 & 69.50 \\
\cmidrule(lr){2-12}
& \multirow{2}{*}{W2A16} & \multirow{2}{*}{GPTQ} & Raw
& 183.30 & 108.62 & 50.51 & 53.65 & 27.14 & 20.07 & 29.12 & 36.10 \\
& & & DEAC
& 10.62 & 16.19 & 58.96 & 74.37 & 47.80 & 33.78 & 68.42 & 56.67 \\
\midrule
\multirow{3}{*}{Mistral-7B} & FP & -- & Full
& 4.90 & 8.00 & 71.82 & 79.76 & 59.08 & 48.83 & 79.65 & 67.83 \\
\cmidrule(lr){2-12}
& \multirow{2}{*}{W2A16} & \multirow{2}{*}{GPTQ} & Raw
& 1535.56 & 1891.77 & 48.15 & 54.62 & 26.83 & 23.75 & 27.54 & 36.18 \\
& & & DEAC
& 14.12 & 17.96 & 54.22 & 69.42 & 38.88 & 24.41 & 57.19 & 48.82 \\
\bottomrule
\end{tabular*}
\caption{Representative PPL and accuracy results on language modeling and zero-shot tasks, with full results in Appendix~C.1. FP/Full denotes the full-precision model without quantization, and Raw denotes the uncompensated quantized model.}
\label{tab:main_results}
\endgroup
\end{table*}

\subsection{Cross-Layer Correction Mapping}
\label{sec:mapping}
Delayed compensation introduces a cross-layer mismatch between where a correction is generated and where it is injected. A correction generated at block $l$ may be injected after $k_l$ subsequent quantized blocks, where the hidden-state scale and direction have changed. DEAC therefore learns a lightweight mapping $T_{l,k}(\cdot)$ to adapt the correction to its scheduled injection point.
For each source layer $l$, all candidate delays share a low-rank trunk:
\begin{equation}
\begin{aligned}
r_{l,k}
&=
\gamma_{l,k}\odot U_l^{T}\operatorname{RMSNorm}(c_l)
+
b_{l,k}, \\
T_{l,k}(c_l)
&=
\beta_{l,k} c_l
+
V_l^{T} r_{l,k},
\end{aligned}
\label{eq:cross_layer_mapping}
\end{equation}
where $U_l^{T}\in\mathbb{R}^{r_T\times d}$ and $V_l^{T}\in\mathbb{R}^{d\times r_T}$ are shared low-rank mapping factors, while $\beta_{l,k}$, $\gamma_{l,k}$, and $b_{l,k}$ are delay-specific. The scalar path preserves the original correction direction, and the low-rank path adapts it to different injection delays.

After the schedule is fixed, the server trains the delay mappings $\{T_{l,k}\}_{k\in\mathcal{F}_l}$ in a single run by sampling one feasible delay $k$ per mini-batch. The low-rank factors $U_l^T$ and $V_l^T$ are shared across delays, while only the delay-specific parameters $\beta_{l,k}$, $\gamma_{l,k}$, and $b_{l,k}$ change for different $k$, reducing the training burden of supporting multiple injection delays. The detailed training objective is provided in Appendix~A.5. At inference time, the auxiliary device computes $c_l$, applies $T_{l,k_l}(\cdot)$ locally, and sends the mapped correction to the main device for delayed injection.

\begin{table*}[t]
\centering
\begingroup
\scriptsize
\setlength{\tabcolsep}{2.0pt}
\renewcommand{\arraystretch}{0.40}
\setlength{\aboverulesep}{0.03ex}
\setlength{\belowrulesep}{0.2ex}
\setlength{\cmidrulesep}{0.03ex}

\begin{tabular*}{\textwidth}{@{\extracolsep{\fill}}lllccc@{\hspace{0.45em}}lllccc@{}}
\toprule
\multicolumn{6}{c}{W2A16} & \multicolumn{6}{c}{W3A16} \\
\cmidrule(lr){1-6}\cmidrule(lr){7-12}
Model & Quantizer & Method & WT2 $\downarrow$ & C4 $\downarrow$ & Avg. Acc. $\uparrow$ &
Model & Quantizer & Method & WT2 $\downarrow$ & C4 $\downarrow$ & Avg. Acc. $\uparrow$ \\
\midrule
\multirow{5}{*}{LLaMA-2} & \multirow{5}{*}{OmniQuant} & Quantized & 8.93 & 13.58 & 46.81 &
\multirow{5}{*}{LLaMA-2} & \multirow{5}{*}{QuIP\#} & Quantized & 6.19 & 6.82 & 60.48 \\
& & RILQ & 8.32 & 12.60 & 50.95 &
& & RILQ & \textbf{5.34} & 6.92 & 60.33 \\
& & QERA & 8.60 & 13.29 & 49.00 &
& & QERA & $4.54{\times}10^3$ & $3.89{\times}10^3$ & 35.78 \\
& & QwT & 20.46 & 21.09 & 45.57 &
& & QwT & NaN & $1.14{\times}10^3$ & 35.90 \\
& & DEAC & \textbf{6.54} & \textbf{9.34} & \textbf{55.08} &
& & DEAC & 6.04 & \textbf{6.59} & \textbf{61.34} \\
\cmidrule(lr){1-6}\cmidrule(lr){7-12}
\multirow{5}{*}{LLaMA-3} & \multirow{5}{*}{OmniQuant} & Quantized & 57.93 & 58.89 & 41.78 &
\multirow{5}{*}{LLaMA-2} & \multirow{5}{*}{LeanQuant} & Quantized & 5.62 & 7.47 & 61.66 \\
& & RILQ & 15.19 & 22.53 & 51.65 &
& & RILQ & 5.51 & 7.35 & \textbf{62.37} \\
& & QERA & 68.07 & 90.47 & 40.35 &
& & QERA & 5.51 & 7.25 & 59.43 \\
& & QwT & $1.00{\times}10^6$ & $3.11{\times}10^5$ & 35.81 &
& & QwT & 12.82 & 16.83 & 51.18 \\
& & DEAC & \textbf{12.82} & \textbf{17.85} & \textbf{54.72} &
& & DEAC & \textbf{5.30} & \textbf{6.88} & 62.22 \\
\cmidrule(lr){1-6}\cmidrule(lr){7-12}
\multirow{5}{*}{Qwen2.5-14B} & \multirow{5}{*}{GPTQ} & Quantized & 183.30 & 108.62 & 36.10 &
\multirow{5}{*}{LLaMA-3} & \multirow{5}{*}{QuIP\#} & Quantized & 6.43 & 9.74 & 65.50 \\
& & RILQ & 19.03 & 21.98 & 47.85 &
& & RILQ & 6.41 & 9.56 & 65.50 \\
& & QERA & 78.91 & 68.46 & 37.12 &
& & QERA & 6.64 & 10.00 & 65.30 \\
& & QwT & $2.84{\times}10^6$ & $1.50{\times}10^6$ & 35.14 &
& & QwT & 113.55 & 178.09 & 41.88 \\
& & DEAC & \textbf{10.62} & \textbf{16.19} & \textbf{56.67} &
& & DEAC & \textbf{6.02} & \textbf{8.98} & \textbf{67.09} \\
\cmidrule(lr){1-6}\cmidrule(lr){7-12}
\multirow{5}{*}{Mistral-7B} & \multirow{5}{*}{GPTQ} & Quantized & 1535.56 & 1891.77 & 36.18 &
\multirow{5}{*}{Qwen2.5-3B} & \multirow{5}{*}{SignRoundV2} & Quantized & 8.56 & 15.01 & 60.90 \\
& & RILQ & 27.90 & 27.53 & 47.11 &
& & RILQ & 8.47 & 14.87 & 61.91 \\
& & QERA & 143.68 & 145.18 & 36.76 &
& & QERA & 9.54 & 16.96 & 61.08 \\
& & QwT & $2.57{\times}10^3$ & $1.71{\times}10^3$ & 36.54 &
& & QwT & 25.90 & 43.36 & 39.72 \\
& & DEAC & \textbf{14.12} & \textbf{17.96} & \textbf{48.82} &
& & DEAC & \textbf{8.18} & \textbf{13.93} & \textbf{62.04} \\
\bottomrule
\end{tabular*}
\caption{Representative comparison with compensation baselines. The left and right panels report different selected settings under W2A16 and W3A16. Best compensation results within each setting are bolded.}
\label{tab:baseline_comparison_compact}
\endgroup
\end{table*}
\section{Experiments}
We evaluate DEAC in terms of its effectiveness across quantized LLMs and tasks, the contribution of modules, the trade-off between accuracy recovery and deployment cost, and the communication feasibility of auxiliary execution.

\subsection{Experimental Setup}

\subsubsection{Models and Quantization Settings}
We evaluate DEAC on decoder-only LLMs from different model families and scales, including LLaMA-2-7B~\cite{Touvron2023Llama2}, LLaMA-3-8B~\cite{Grattafiori2024Llama3}, Mistral-7B~\cite{Jiang2023Mistral7B}, Qwen2.5-3B, and Qwen2.5-14B~\cite{Yang2024Qwen25}. We pair them with representative post-training quantization methods, including OmniQuant~\cite{Shao2024OmniQuant}, QuIP\#~\cite{Tseng2024QuIPSharp}, GPTQ~\cite{Frantar2023GPTQ}, LeanQuant~\cite{Zhang2025LeanQuant}, and SignRoundV2~\cite{Cheng2025SignRoundV2}. The main experiments focus on W2A16 and W3A16 settings. 

\subsubsection{Tasks and Evaluation Metrics}
We evaluate language modeling with perplexity (PPL) on WikiText-2 and C4~\cite{Merity2017PointerSentinel,li-etal-2026-cipo,Raffel2020T5}. WikiText-2 uses the full test split, and C4 uses 256 held-out validation samples disjoint from calibration. We evaluate zero-shot reasoning with accuracy on WinoGrande (WG)~\cite{Sakaguchi2020WinoGrande}, PIQA~\cite{Bisk2020PIQA}, HellaSwag (HS)~\cite{Zellers2019HellaSwag}, ARC-Challenge (ARC-C), and ARC-Easy (ARC-E)~\cite{Clark2018ARC}. We also report storage, per-token compute, and runtime communication cost for auxiliary correction.
We also report recovery, which measures the fraction of quantization degradation recovered by compensation. For zero-shot accuracy, we report the absolute improvement over the raw quantized model. The recovery definition is provided in Appendix~B.1.

\subsubsection{Implementation Details}
The compensation modules are built on a C4 calibration split with 320 samples and maximum length $512$, and test results use disjoint evaluation data. Unless otherwise stated, DEAC compensates all blocks using RQ4 with group size 128, a channel keep ratio of 1.0, and candidate delays $k\in\{1,2,3\}$. We evaluate RQ3/RQ4 and keep ratios in $\{0.1,0.3,0.5,0.7,1.0\}$ in the resource study. The cross-layer mapping uses rank $r_T=64$, and the optional attention-side branch uses rank $r_A=16$. They are trained for $10{,}000$ and $600$ steps, respectively. Optimizer settings and loss weights are provided in Appendix~B.2.

\subsection{Main Results}
Table~\ref{tab:main_results} shows that DEAC improves both language modeling and zero-shot reasoning in representative settings. On the anchor LLaMA-2-7B OmniQuant W2A16 setting, DEAC reduces WikiText-2 PPL from $8.93$ to $6.54$ and C4 PPL from $13.58$ to $9.34$, while improving average zero-shot accuracy from $46.81\%$ to $55.08\%$. The W3A16 result on the same backbone shows a smaller but consistent gain, indicating that DEAC remains useful when the quantized model is less degraded. The LLaMA-3-8B, Qwen2.5-14B, and Mistral-7B cases further show that the recovery extends beyond the anchor model and quantizer. Across the full results in Appendix~C.1, DEAC reduces PPL in every W2A16 and W3A16 setting, with average relative reductions of $33.9\%$ on WikiText-2 and $34.6\%$ on C4, and improves average zero-shot accuracy by $6.49 \%$  over raw quantized models.

\subsection{Comparison with Baselines}
We compare DEAC with three state-of-the-art QEC methods. RILQ refines low-rank adapters on the quantized model, QERA reconstructs quantization errors with low-rank factors, and QwT applies weight-transformation based compensation. For these baselines, we use the official implementations and evaluate them under the same model, quantization method, calibration split, task protocol, and scoring rule.

\subsubsection{Performance Comparison}

Table~\ref{tab:baseline_comparison_compact} reports QEC comparisons under W2A16 and W3A16, with full results and recovery scores provided in Appendix~C.2. DEAC consistently improves over QEC baselines across severe-degradation W2A16 and milder W3A16 settings. QERA and QwT suffer from instability in extreme cases, with PPL reaching the $10^5$–$10^6$ scale. QwT also produces NaN on LLaMA-2-7B with QuIP\# under W3A16, while RILQ is more stable but recovers less than DEAC in severely damaged cases.

The full baseline results in Appendix~C.2 confirm this trend across all evaluated settings. Across W2A16, DEAC ranks first in $13$ of $16$ PPL entries and second in the remaining $3$, and ranks first in $7$ of $8$ average-accuracy entries. 

\subsubsection{Storage and Compute Overhead}

We next examine whether DEAC remains efficient after accounting for auxiliary resources. On LLaMA-2-7B with OmniQuant W2A16, DEAC varies the RQ bit-width and retained-channel fraction, while RILQ and QERA vary the compensation rank. We report the extra storage and per-token computation required by one compensated layer.

\begin{figure}[t]
\centering
\begin{subfigure}[t]{0.495\columnwidth}
\centering
\includegraphics[width=\linewidth]{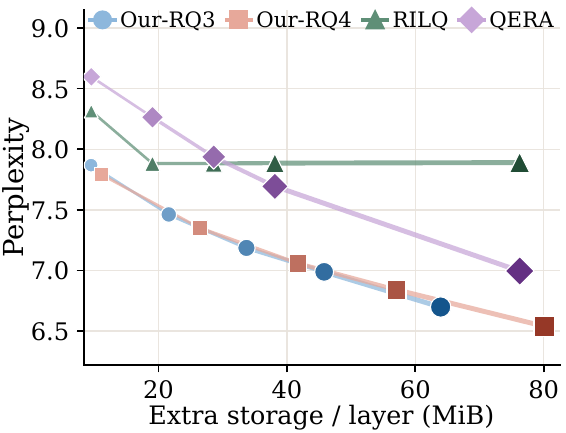}
\caption{Storage}
\label{fig:resource_tradeoff_storage}
\end{subfigure}
\hfill
\begin{subfigure}[t]{0.495\columnwidth}
\centering
\includegraphics[width=\linewidth]{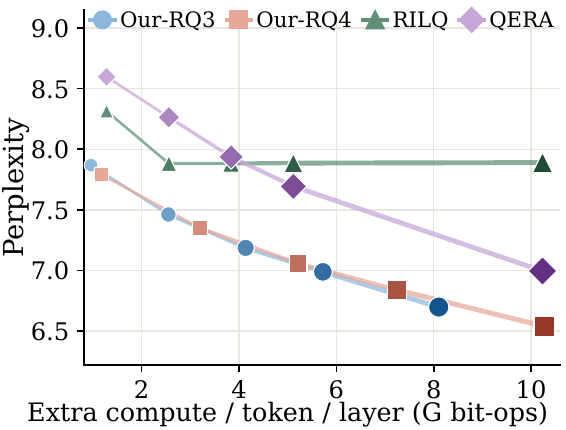}
\caption{Compute}
\label{fig:resource_tradeoff_compute}
\end{subfigure}
\caption{Performance--resource trade-off on LLaMA-2-7B with OmniQuant W2A16. Each point reports WikiText-2 perplexity under one compensation configuration, and larger points indicate larger retained-channel fractions for DEAC or higher ranks for low-rank baselines.}

\label{fig:resource_tradeoff}
\end{figure}

Figure~\ref{fig:resource_tradeoff} shows that DEAC achieves a better resource-performance balance than the low-rank compensation baselines. For DEAC, larger points correspond to larger retained-channel fractions $\rho\in\{0.1,0.3,0.5,0.7,1.0\}$ under RQ3 or RQ4 residual quantization. For RILQ and QERA, larger points correspond to higher compensation ranks in $\{64,128,192,256,512\}$. The smallest RQ3 setting requires $9.50$ MiB of storage and $0.96$ G bit-ops per token per layer, while achieving a WikiText-2 PPL of $7.87$. It outperforms RILQ rank64 and QERA rank64 with comparable storage and lower computation. QwT is omitted from the plot because its WikiText-2 PPL is much worse at comparable overhead.

\subsection{Ablation Study}
We conduct ablation studies to identify the gains brought by three main components of DEAC: the error-aware compensation module, the layer-and-delay scheduling policy, and the cross-layer mapping used for delayed correction injection.

\subsubsection{Compensation Module}

We first evaluate the compensation module by progressively enabling its two correction paths. Starting from the raw quantized model, we add the first-order MLP correction and then enable the optional attention-side correction, while keeping the layer schedule and cross-layer mapping fixed.

Table~\ref{tab:ablation_comp_module} shows that the first-order MLP correction accounts for most of the language-modeling recovery, reducing WikiText-2 PPL from $8.93$ to $6.67$ and C4 PPL from $13.58$ to $9.77$. The zero-shot results in Appendix~D.1 show the same trend across tasks, where average accuracy increases from $46.81\%$ to $54.07\%$ with MLP correction and further to $55.08\%$ with the optional attention-side branch. These results support the use of the delayed MLP correction branch as the main recovery path and the attention-side branch as an optional refinement mechanism.

\subsubsection{Layer and Delay Scheduling}

We first compare layer-priority strategies under a budget of eight compensated layers in Table~\ref{tab:ablation_layer_priority}, and then summarize layer-budget and delay-assignment analyses with full results in Appendix~D.2.

\begin{table}[t]
\centering

\small
\setlength{\tabcolsep}{3.0pt}
\begin{tabular*}{\columnwidth}{@{\extracolsep{\fill}}lcccc@{}}
\toprule
Variant & MLP corr. & Attn. corr. & WikiText-2 $\downarrow$ & C4 $\downarrow$ \\
\midrule
Quantized & \(\times\) & \(\times\) & 8.93 & 13.58 \\

MLP comp. & \(\checkmark\) & \(\times\) & 6.67 & 9.77 \\
MLP+Attn. comp. & \(\checkmark\) & \(\checkmark\) & 6.54 & 9.34 \\
\bottomrule
\end{tabular*}
\caption{Ablation of compensation modules.}
\label{tab:ablation_comp_module}
\end{table}

\begin{table}[t]
\centering

\small
\setlength{\tabcolsep}{3.0pt}
\begin{tabular*}{\columnwidth}{@{\extracolsep{\fill}}lccc@{}}
\toprule
Priority strategy & WikiText-2 $\downarrow$ & C4 $\downarrow$ & Avg. Acc. $\uparrow$ \\
\midrule
DEAC priority & 8.00 & 11.82 & 50.52 \\
Greedy priority & 7.98 & 11.73 & 50.56 \\
Random priority & 8.05 & 12.16 & 48.22 \\
Sensitivity-only priority & 7.98 & 12.13 & 48.78 \\
Sequential priority & 8.27 & 12.14 & 50.33 \\
\bottomrule
\end{tabular*}
\caption{Ablation of layer priority estimation.}
\label{tab:ablation_layer_priority}
\end{table}
Table~\ref{tab:ablation_layer_priority} compares layer selection under the same $K=8$ budget, compensation module, and delay mapping. DEAC priority closely matches the greedy calibration-set upper bound, with negligible differences in PPL and accuracy. It also outperforms random, sensitivity-only, and sequential selection, validating the use of correction magnitude, prediction alignment, and propagation survival. 

The remaining scheduling analyses in Appendix~D.2 show that increasing the layer budget from $K=4$ to $K=32$ consistently improves WikiText-2 PPL, C4 PPL, and average accuracy, while DEAC delay assignment improves over random assignment under heterogeneous delay capacity. 

\subsubsection{Cross-Layer Correction Mapping}
We isolate the mapping used for delayed injection by comparing raw delayed correction with learned cross-layer correction.
\begin{table}[t]
\centering
\small
\setlength{\tabcolsep}{3.0pt}
\begin{tabular*}{\columnwidth}{@{\extracolsep{\fill}}lcc@{}}
\toprule
Variant & WikiText-2 $\downarrow$ & C4 $\downarrow$ \\
\midrule
Quantized & 8.93 & 13.58 \\
Delayed comp. w/o mapping & 7.88 & 11.72 \\
Delayed comp. w/ mapping & 6.54 & 9.34 \\
\bottomrule
\end{tabular*}
\caption{Ablation of cross-layer correction mapping.}
\label{tab:ablation_mapping_ppl}
\end{table}
Table~\ref{tab:ablation_mapping_ppl} shows that delayed compensation already reduces WikiText-2 and C4 PPL from $8.93$ and $13.58$ to $7.88$ and $11.72$. The learned mapping further lowers them to $6.54$ and $9.34$. The zero-shot results in Appendix~D.1 show a similar $5.0\%$ average accuracy gain over raw delayed injection, demonstrating the benefit of adapting corrections to later injection points.

\subsection{Communication Feasibility Analysis}

DEAC relies on auxiliary devices to return delayed correction signals. We evaluate whether the resulting communication latency can be absorbed by the main device without blocking inference under representative link settings.

\begin{table}[t]
\centering
{\small
\begin{tabular*}{\columnwidth}{@{\extracolsep{\fill}}llr@{}}
\toprule
Transfer & Direction & Size (KiB) \\
\midrule
Delayed MLP packet $\mathcal{P}_l$ & Main $\to$ Aux. & 72.50 \\
Mapped correction $T_{l,k}(c_l)$   & Aux. $\to$ Main &  8.00 \\
Delayed MLP total                  & Bidirectional   & 80.50 \\
\midrule
Attention input $h_l$              & Main $\to$ Aux. &  8.00 \\
Attention correction $e_l$         & Aux. $\to$ Main &  8.00 \\
MLP + attention total              & Bidirectional   & 96.50 \\
\bottomrule
\end{tabular*}\par
}
\caption{Runtime communication per compensated layer.}
\label{tab:runtime_comm_overhead}
\end{table}

\begin{figure}[!h]
\centering
\includegraphics[width=\columnwidth]{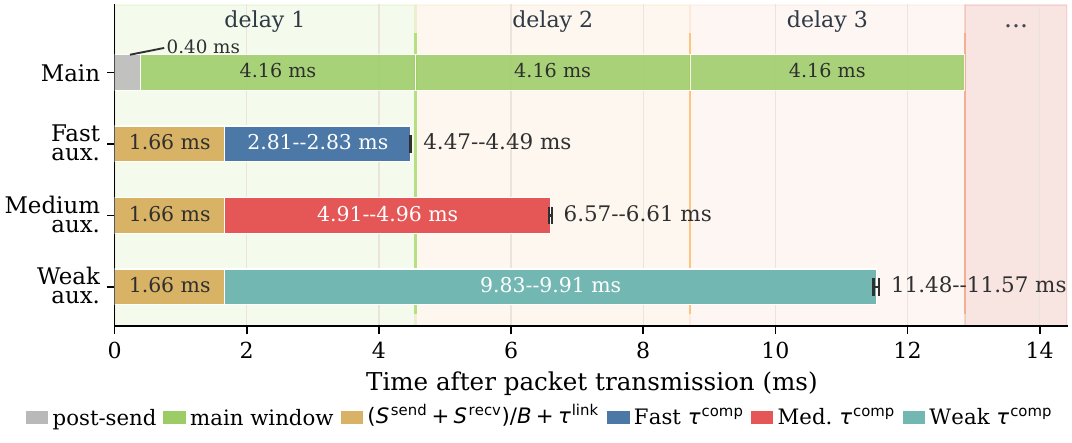}
\caption{Runtime timeline of delayed MLP correction under the local timing simulation.}
\label{fig:required_delay_timeline_mlp}
\end{figure}

Table~\ref{tab:runtime_comm_overhead} reports the runtime payloads for one compensated layer in the LLaMA-2-7B OmniQuant W2A16 setting. The delayed MLP branch transfers the packet $\mathcal{P}_l=\{u_l,g_l^q,p_l^q,a_l^q\}$ from the main device to the auxiliary device and returns the mapped correction $T_{l,k}(c_l)$, yielding $80.50$ KiB bidirectional traffic per compensated layer. We use this payload to estimate transfer time.

We evaluate whether delayed MLP corrections can return before scheduled injection using a local timing simulation based on NVIDIA A800 measurements. Return time includes payload transfer, auxiliary computation, and fixed link latency. Figure~\ref{fig:required_delay_timeline_mlp} shows that the delayed MLP branch meets delay 1, delay 2, and delay 3 on fast, medium, and weak auxiliary devices, respectively, enabling compensation without blocking the main quantized forward path. The optional attention-side branch has a stricter synchronous window and is analyzed in Appendix~E.1 with full simulation settings and bandwidth-latency sensitivity results. 

\section{Conclusion}
This paper presented DEAC, an error-aware auxiliary compensation framework for low-bit LLM inference. DEAC keeps the quantized model as a standalone main path and uses auxiliary computation to produce asynchronous corrections. It combines compact first-order MLP correction, layer and delay selection under auxiliary resource budgets, and cross-layer correction mapping to preserve correction utility after delayed injection. Experiments across low-bit LLM settings show consistent recovery over quantized models and favorable resource trade-offs over compensation baselines. Future work will further evaluate and improve DEAC in real edge deployment environments.

\section*{Acknowledgments}
This work is supported by National Natural Science Foundation of China (Project 62502412), Guangdong Province (Project 2024QN11X097), Guangdong Basic and Applied Basic Research Foundation (Project 2025A1515140095), HKUST-HKUST(GZ) Cross-campus Collaborative Research Scheme under the “1+1+1” Joint Funding Program (G\_2025\_081), and Science and Technology Development Fund of the Macau S.A.R. and the Open Research Project of State Key Laboratory of Internet of Things for Smart City (University of Macau) (No. IOTSC/ORP04/2027).

\bibliography{aaai2027}

@inproceedings{li-etal-2026-cipo,
  title={CiPO: Counterfactual Unlearning for Large Reasoning Models through Iterative Preference Optimization},
  author={Li, Junyi and Chen, Yongqiang and Ding, Ningning},
  booktitle={Proceedings of the 64th Annual Meeting of the Association for Computational Linguistics (Volume 1: Long Papers)},
  pages={3152--3170},
  year={2026}
}

@article{Wen_Zhang_Yang_Ding_2026, title={FedShard: Federated Unlearning with Efficiency Fairness and Performance Fairness}, volume={40}, url={https://ojs.aaai.org/index.php/AAAI/article/view/39895}, DOI={10.1609/aaai.v40i32.39895}, abstractNote={To protect clients’ right to be forgotten in federated learning, federated unlearning aims to remove the data contribution of leaving clients from the global learned model. While current studies mainly focused on enhancing unlearning efficiency and effectiveness, the crucial aspects of efficiency fairness and performance fairness among decentralized clients during unlearning have remained largely unexplored. In this study, we introduce FedShard, the first federated unlearning algorithm designed to concurrently guarantee both efficiency fairness and performance fairness. FedShard adaptively addresses the challenges introduced by dilemmas among convergence, unlearning efficiency, and unlearning fairness. Furthermore, we propose two novel metrics to quantitatively assess the fairness of unlearning algorithms, which we prove to satisfy well-known properties in other existing fairness measurements. Our theoretical analysis and numerical evaluation validate FedShard’s fairness in terms of both unlearning performance and efficiency. We demonstrate that FedShard mitigates unfairness risks such as cascaded leaving and poisoning attacks and realizes more balanced unlearning costs among clients. Experimental results indicate that FedShard accelerates the data unlearning process 1.3-6.2 times faster than retraining from scratch and 4.9 times faster than the state-of-the-art exact unlearning methods.}, number={32}, journal={Proceedings of the AAAI Conference on Artificial Intelligence}, author={Wen, Siyuan and Zhang, Meng and Yang, Yang and Ding, Ningning}, year={2026}, month={Mar.}, pages={26841–26848} }

@inproceedings{10.24963/ijcai.2026/673,
author = {Zeng, Jiahao and Tang, Ming and Ding, Ningning},
title = {Learning to route LLMs from implicit cost-performance preferences via meta-learning},
year = {2026},
isbn = {978-1-956792-09-6},
url = {https://doi.org/10.24963/ijcai.2026/673},
doi = {10.24963/ijcai.2026/673},
booktitle = {Proceedings of the Thirty-Fifth International Joint Conference on Artificial Intelligence},
articleno = {654},
numpages = {9},
location = {Bremen, Germany},
series = {IJCAI '26},
pages = {6045--6053}
}

@inproceedings{lu-etal-2025-demystifying,
    title = "Demystifying Small Language Models for Edge Deployment",
    author = "Lu, Zhenyan  and
      Li, Xiang  and
      Cai, Dongqi  and
      Yi, Rongjie  and
      Liu, Fangming  and
      Liu, Wei  and
      Luan, Jian  and
      Zhang, Xiwen  and
      Lane, Nicholas D.  and
      Xu, Mengwei",
    editor = "Che, Wanxiang  and
      Nabende, Joyce  and
      Shutova, Ekaterina  and
      Pilehvar, Mohammad Taher",
    booktitle = "Proceedings of the 63rd Annual Meeting of the Association for Computational Linguistics (Volume 1: Long Papers)",
    month = jul,
    year = "2025",
    address = "Vienna, Austria",
    publisher = "Association for Computational Linguistics",
    url = "https://aclanthology.org/2025.acl-long.718/",
    doi = "10.18653/v1/2025.acl-long.718",
    pages = "14747--14764",
    ISBN = "979-8-89176-251-0"
}

@inproceedings{zhan2026prism,
  title={Prism: Privacy-aware routing for adaptive cloud--edge llm inference via semantic sketch collaboration},
  author={Zhan, Junfei and Shen, Haoxun and Lin, Zheng and He, Tengjiao},
  booktitle={Proceedings of the AAAI Conference on Artificial Intelligence},
  volume={40},
  number={33},
  pages={28150--28158},
  year={2026}
}

@inproceedings{tian2026diaa,
  title={DIAA: A Decoding-Efficient Inference Acceleration Approach for On-Device Large Language Models},
  author={Tian, Hao and Lu, Sheng and Tian, Fuwen and Cui, Guangming and Li, Zheng and Zhang, Xuyun and Sheng, Quan Z and Dou, Wanchun},
  booktitle={Proceedings of the AAAI Conference on Artificial Intelligence},
  volume={40},
  number={31},
  pages={25896--25904},
  year={2026}
}

@inproceedings{zhao-etal-2025-ptq1,
    title = "{PTQ}1.61: Push the Real Limit of Extremely Low-Bit Post-Training Quantization Methods for Large Language Models",
    author = "Zhao, Jiaqi  and
      Zhang, Miao  and
      Wang, Ming  and
      Shang, Yuzhang  and
      Zhang, Kaihao  and
      Guan, Weili  and
      Wang, Yaowei  and
      Zhang, Min",
    editor = "Che, Wanxiang  and
      Nabende, Joyce  and
      Shutova, Ekaterina  and
      Pilehvar, Mohammad Taher",
    booktitle = "Proceedings of the 63rd Annual Meeting of the Association for Computational Linguistics (Volume 1: Long Papers)",
    month = jul,
    year = "2025",
    address = "Vienna, Austria",
    publisher = "Association for Computational Linguistics",
    url = "https://aclanthology.org/2025.acl-long.225/",
    doi = "10.18653/v1/2025.acl-long.225",
    pages = "4483--4502",
    ISBN = "979-8-89176-251-0"
}

@inproceedings{chang-etal-2025-inputs,
    title = "Why Do Some Inputs Break Low-Bit {LLM} Quantization?",
    author = "Chang, Ting-Yun  and
      Zhang, Muru  and
      Thomason, Jesse  and
      Jia, Robin",
    editor = "Christodoulopoulos, Christos  and
      Chakraborty, Tanmoy  and
      Rose, Carolyn  and
      Peng, Violet",
    booktitle = "Proceedings of the 2025 Conference on Empirical Methods in Natural Language Processing",
    month = nov,
    year = "2025",
    address = "Suzhou, China",
    publisher = "Association for Computational Linguistics",
    url = "https://aclanthology.org/2025.emnlp-main.168/",
    doi = "10.18653/v1/2025.emnlp-main.168",
    pages = "3410--3429",
    ISBN = "979-8-89176-332-6"
}

@inproceedings{Dettmers2023QLoRA,
  title     = {QLoRA: Efficient Finetuning of Quantized LLMs},
  author    = {Dettmers, Tim and Pagnoni, Artidoro and Holtzman, Ari and Zettlemoyer, Luke},
  booktitle = {Advances in Neural Information Processing Systems},
  volume    = {36},
  pages     = {10088--10115},
  year      = {2023}
}

@inproceedings{lin2024awq,
  title     = {{AWQ}: Activation-aware Weight Quantization for On-Device LLM Compression and Acceleration},
  author    = {Lin, Ji and Tang, Jiaming and Tang, Haotian and Yang, Shang and Chen, Wei-Ming and Wang, Wei-Chen and Xiao, Guangxuan and Dang, Xingyu and Gan, Chuang and Han, Song},
  booktitle = {Proceedings of Machine Learning and Systems},
  volume    = {6},
  pages     = {87--100},
  year      = {2024}
}

@inproceedings{Li2024LoftQ,
  title     = {LoftQ: LoRA-Fine-Tuning-Aware Quantization for Large Language Models},
  author    = {Li, Yuhui and Yu, Yu and Liang, Chen and He, Pengcheng and Karampatziakis, Nikos and Chen, Weizhu and Zhao, Tuo},
  booktitle = {International Conference on Learning Representations},
  year      = {2024}
}

@inproceedings{Kuang2024FederatedScopeLLM,
  title     = {FederatedScope-LLM: A Comprehensive Package for Fine-tuning Large Language Models in Federated Learning},
  author    = {Kuang, Weirui and Qian, Bingchen and Li, Zitao and Chen, Daoyuan and Gao, Dawei and Pan, Xuchen and Xie, Yuexiang and Li, Yaliang and Ding, Bolin and Zhou, Jingren},
  booktitle = {Proceedings of the 30th ACM SIGKDD Conference on Knowledge Discovery and Data Mining},
  pages     = {5260--5271},
  year      = {2024}
}

@inproceedings{Patel2024Splitwise,
  title     = {Splitwise: Efficient Generative LLM Inference Using Phase Splitting},
  author    = {Patel, Pratyush and Choukse, Esha and Zhang, Chaojie and Shah, Aashaka and Goiri, I{\~n}igo and Maleki, Saeed and Bianchini, Ricardo},
  booktitle = {Proceedings of the ACM/IEEE 51st Annual International Symposium on Computer Architecture},
  pages     = {118--132},
  year      = {2024}
}

@inproceedings{Cai2024EdgeLLM,
  title     = {Edge-LLM: A Collaborative Framework for Large Language Model Serving in Edge Computing},
  author    = {Cai, F. and Yuan, D. and Yang, Z. and Cui, L.},
  booktitle = {Proceedings of the IEEE International Conference on Web Services},
  pages     = {799--809},
  year      = {2024},
  organization = {IEEE}
}

@inproceedings{Merity2017PointerSentinel,
  title     = {Pointer Sentinel Mixture Models},
  author    = {Merity, Stephen and Xiong, Caiming and Bradbury, James and Socher, Richard},
  booktitle = {International Conference on Learning Representations},
  year      = {2017}
}

@article{Raffel2020T5,
  title   = {Exploring the Limits of Transfer Learning with a Unified Text-to-Text Transformer},
  author  = {Raffel, Colin and Shazeer, Noam and Roberts, Adam and Lee, Katherine and Narang, Sharan and Matena, Michael and Zhou, Yanqi and Li, Wei and Liu, Peter J.},
  journal = {Journal of Machine Learning Research},
  volume  = {21},
  number  = {140},
  pages   = {1--67},
  year    = {2020}
}

@inproceedings{Sakaguchi2020WinoGrande,
  title     = {{WinoGrande}: An Adversarial Winograd Schema Challenge at Scale},
  author    = {Sakaguchi, Keisuke and Le Bras, Ronan and Bhagavatula, Chandra and Choi, Yejin},
  booktitle = {Proceedings of the AAAI Conference on Artificial Intelligence},
  volume    = {34},
  number    = {05},
  pages     = {8732--8740},
  year      = {2020},
  doi       = {10.1609/aaai.v34i05.6399}
}

@inproceedings{Bisk2020PIQA,
  title     = {{PIQA}: Reasoning about Physical Commonsense in Natural Language},
  author    = {Bisk, Yonatan and Zellers, Rowan and Le Bras, Ronan and Gao, Jianfeng and Choi, Yejin},
  booktitle = {Proceedings of the AAAI Conference on Artificial Intelligence},
  volume    = {34},
  number    = {05},
  pages     = {7432--7439},
  year      = {2020},
  doi       = {10.1609/aaai.v34i05.6239}
}

@inproceedings{Zellers2019HellaSwag,
  title={{HellaSwag}: Can a machine really finish your sentence?},
  author={Zellers, Rowan and Holtzman, Ari and Bisk, Yonatan and Farhadi, Ali and Choi, Yejin},
  booktitle={Proceedings of the 57th annual meeting of the association for computational linguistics},
  pages={4791--4800},
  year={2019}
}

@article{Clark2018ARC,
  title         = {Think you have Solved Question Answering? Try {ARC}, the {AI2} Reasoning Challenge},
  author        = {Clark, Peter and Cowhey, Isaac and Etzioni, Oren and Khot, Tushar and Sabharwal, Ashish and Schoenick, Carissa and Tafjord, Oyvind},
  journal       = {arXiv preprint arXiv:1803.05457},
  year          = {2018},
  eprint        = {1803.05457},
  archivePrefix = {arXiv}
}

@article{Touvron2023Llama2,
  title         = {{Llama 2}: Open Foundation and Fine-Tuned Chat Models},
  author        = {Touvron, Hugo and Martin, Louis and Stone, Kevin and Albert, Peter and Almahairi, Amjad and Babaei, Yasmine and Bashlykov, Nikolay and Batra, Soumya and Bhargava, Prajjwal and Bhosale, Shruti and others},
  journal       = {arXiv preprint arXiv:2307.09288},
  year          = {2023},
  eprint        = {2307.09288},
  archivePrefix = {arXiv}
}

@article{Grattafiori2024Llama3,
  title         = {The {Llama 3} Herd of Models},
  author        = {Grattafiori, Aaron and Dubey, Abhimanyu and Jauhri, Abhinav and Pandey, Abhinav and Kadian, Abhishek and Al-Dahle, Ahmad and Letman, Aiesha and Mathur, Akhil and Schelten, Alan and Vaughan, Alex and others},
  journal       = {arXiv preprint arXiv:2407.21783},
  year          = {2024},
  eprint        = {2407.21783},
  archivePrefix = {arXiv}
}

@article{Jiang2023Mistral7B,
  title         = {{Mistral 7B}},
  author        = {Jiang, Albert Q. and Sablayrolles, Alexandre and Mensch, Arthur and Bamford, Chris and Chaplot, Devendra Singh and de las Casas, Diego and Bressand, Florian and Lengyel, Gianna and Lample, Guillaume and Saulnier, Lucile and others},
  journal       = {arXiv preprint arXiv:2310.06825},
  year          = {2023},
  eprint        = {2310.06825},
  archivePrefix = {arXiv}
}

@article{Yang2024Qwen25,
  title         = {{Qwen2.5} Technical Report},
  author        = {Yang, An and Yang, Baosong and Zhang, Beichen and Hui, Binyuan and Zheng, Bo and Yu, Bowen and Li, Chengyuan and Liu, Dayiheng and Huang, Fei and Wei, Haoran and others},
  journal       = {arXiv preprint arXiv:2412.15115},
  year          = {2024},
  eprint        = {2412.15115},
  archivePrefix = {arXiv}
}

@inproceedings{Shao2024OmniQuant,
  title={{OmniQuant}: Omnidirectionally calibrated quantization for large language models},
  author={Shao, Wenqi and Chen, Mengzhao and Zhang, Zhaoyang and Xu, Peng and Zhao, Lirui and Li, Zhiqian and Zhang, Kaipeng and Peng, Gao and Qiao, Yu and Luo, Ping},
  booktitle={International Conference on Learning Representations},
  volume={2024},
  pages={45472--45496},
  year={2024}
}

@article{Tseng2024QuIPSharp,
  title={{QuIP}\#: Even better {LLM} quantization with {Hadamard} incoherence and lattice codebooks},
  author={Tseng, Albert and Chee, Jerry and Sun, Qingyao and Kuleshov, Volodymyr and De Sa, Christopher},
  journal={Proceedings of the 41st International Conference on Machine Learning},
  volume={235},
  pages={48630–48656},
  year={2024}
}

@article{Frantar2023GPTQ,
  title={{GPTQ}: Accurate post-training quantization for generative pre-trained transformers},
  author={Frantar, Elias and Ashkboos, Saleh and Hoefler, Torsten and Alistarh, Dan},
  journal={arXiv preprint arXiv:2210.17323},
  year={2022}
}

@inproceedings{Zhang2025LeanQuant,
  title={{LeanQuant}: Accurate and scalable large language model quantization with loss-error-aware grid},
  author={Zhang, Tianyi and Shrivastava, Anshumali},
  booktitle={International Conference on Learning Representations},
  volume={2025},
  pages={35521--35544},
  year={2025}
}

@article{Cheng2025SignRoundV2,
  title={SignRoundV2: Toward Closing the Performance Gap in Extremely Low-Bit Post-Training Quantization for LLMs},
  author={Cheng, Wenhua and Zhang, Weiwei and Guo, Heng and Shen, Haihao and Ma, Zaner},
  journal={arXiv preprint arXiv:2512.04746},
  year={2025}
}

@article{Lee2025RILQ,
  author  = {Geonho Lee and Janghwan Lee and Sukjin Hong and Minsoo Kim and Euijai Ahn and Du-Seong Chang and Jungwook Choi},
  title   = {{RILQ}: Rank-Insensitive {LoRA}-Based Quantization Error Compensation for Boosting 2-Bit Large Language Model Accuracy},
  journal = {Proceedings of the AAAI Conference on Artificial Intelligence},
  volume  = {39},
  number  = {17},
  pages   = {18091--18100},
  year    = {2025},
  doi     = {10.1609/aaai.v39i17.33990}
}

@inproceedings{Zhang2025QERA,
  title={{QERA}: an analytical framework for quantization error reconstruction},
  author={Zhang, Cheng and Wong, Jeffrey TH and Xiao, Can and Constantinides, George and Zhao, Yiren},
  booktitle={International Conference on Learning Representations},
  volume={2025},
  pages={12531--12560},
  year={2025}
}

@inproceedings{Fu2025QwT,
  author    = {Minghao Fu and Hao Yu and Jie Shao and Junjie Zhou and Ke Zhu and Jianxin Wu},
  title     = {Quantization without Tears},
  booktitle = {Proceedings of the IEEE/CVF Conference on Computer Vision and Pattern Recognition},
  pages     = {4462--4472},
  year      = {2025}
}

@article{zhang2025edgeshard,
  title={{EdgeShard}: Efficient llm inference via collaborative edge computing},
  author={Zhang, Mingjin and Shen, Xiaoming and Cao, Jiannong and Cui, Zeyang and Jiang, Shan},
  journal={IEEE Internet of Things Journal},
  volume={12},
  number={10},
  pages={13119--13131},
  year={2025},
  publisher={IEEE}
}

@inproceedings{Liao2024ParallelSFL,
  author    = {Yunming Liao and Yang Xu and Hongli Xu and Zhiwei Yao and Liusheng Huang and Chunming Qiao},
  title     = {{ParallelSFL}: A Novel Split Federated Learning Framework Tackling Heterogeneity Issues},
  booktitle = {Proceedings of the 30th Annual International Conference on Mobile Computing and Networking},
  series    = {MobiCom '24},
  pages     = {845--860},
  year      = {2024},
  publisher = {Association for Computing Machinery},
  doi       = {10.1145/3636534.3690665}
}

@article{Zhang2025SplitFineTuning,
  title={Split fine-tuning for large language models in wireless networks},
  author={Zhang, Songge and Cheng, Guoliang and Wu, Wen and Huang, Xinyu and Song, Lingyang and Shen, Xuemin},
  journal={IEEE Journal of Selected Topics in Signal Processing},
  volume={19},
  number={7},
  pages={1376--1391},
  year={2025},
  publisher={IEEE}
}

@article{Li2025MobiLLM,
  author  = {Liang Li and Xingke Yang and Wen Wu and Hao Wang and Tomoaki Ohtsuki and Xin Fu and Miao Pan and Xuemin Shen},
  title   = {{MobiLLM}: Enabling On-Device Fine-Tuning of Billion-Sized {LLMs} via Server-Assisted Side-Tuning},
  journal = {IEEE Journal of Selected Topics in Signal Processing},
  volume  = {19},
  number  = {7},
  pages   = {1251--1265},
  year    = {2025}
}

@article{Yang2025FedMobiLLM,
  author        = {Xingke Yang and Liang Li and Sicong Li and Liwei Guan and Hao Wang and Xiaoqi Qi and Jiang Liu and Xin Fu and Miao Pan},
  title         = {{Fed MobiLLM}: Efficient Federated {LLM} Fine-Tuning over Heterogeneous Mobile Devices via Server Assisted Side-Tuning},
  journal       = {arXiv preprint arXiv:2508.06765},
  year          = {2025},
  eprint        = {2508.06765},
  archivePrefix = {arXiv},
  primaryClass  = {cs.LG}
}


\clearpage
\appendix

\setcounter{secnumdepth}{3}
\makeatletter
\renewcommand{\subsubsection}{%
  \@startsection{subsubsection}{3}{\z@}%
  {-6pt plus -2pt minus -1pt}%
  {-1em}%
  {\normalsize\bf}%
}
\makeatother

\setcounter{table}{0}
\setcounter{figure}{0}
\setcounter{equation}{0}
\renewcommand{\thetable}{A\arabic{table}}
\renewcommand{\thefigure}{A\arabic{figure}}
\renewcommand{\theequation}{A\arabic{equation}}
\section*{Appendix}
\renewcommand{\thesubsection}{\Alph{subsection}}
\renewcommand{\thesubsubsection}{\thesubsection.\arabic{subsubsection}}

This appendix provides supplementary method details, experimental results, ablations, and communication analyses for DEAC. These materials support the compact presentation in the main paper with detailed definitions, training objectives, and extended evidence. Our implementation of DEAC is available at  \url{https://github.com/Feiye-Ye/DEAC-AAAI27}.

\subsection{DEAC Method Details}

We detail the motivation and training of DEAC's
compensation modules, the calibration procedures for layer priority
and delay compatibility, and the cross-layer mapping objective.

\subsubsection{MLP Branch Oracle Analysis}

To determine whether performance recovery should be centered on the attention branch or the MLP branch, we perform an oracle branch replacement analysis. In this analysis, we run the quantized model but replace the weights of either the attention branch or the MLP branch at selected layers with the corresponding weights from the original full-precision model. All other weights remain quantized.

This replacement can be interpreted as perfect branch-level compensation because it exactly removes the output error caused by quantizing that branch. Let $W_l^{\mathrm{attn},q}$ and $W_l^{\mathrm{attn}}$ denote the quantized and full-precision attention weights at layer $l$. Under the same branch inputs $h_l$ and $u_l$, oracle replacement produces
\begin{equation}
\begin{aligned}
\operatorname{Attn}_l(h_l;W_l^{\mathrm{attn}})
&= \operatorname{Attn}_l(h_l;W_l^{\mathrm{attn},q})
+ \delta_l^{\mathrm{attn}}(h_l),\\
\operatorname{MLP}_l(u_l;W_l^{\mathrm{mlp}})
&= \operatorname{MLP}_l(u_l;W_l^{\mathrm{mlp},q})
+ \delta_l^{\mathrm{mlp}}(u_l),
\end{aligned}
\end{equation}
where $W_l^{b,q}$ and $W_l^b$ denote the quantized and full-precision parameter sets of branch $b\in\{\mathrm{attn},\mathrm{mlp}\}$, respectively. The inputs to the attention and MLP branches are denoted by $h_l$ and $u_l$, while $\delta_l^{\mathrm{attn}}(h_l)$ and $\delta_l^{\mathrm{mlp}}(u_l)$ are the corresponding exact output errors induced by weight quantization.
This means that replacing a branch's quantized weights is equivalent to adding $\delta_l^{\mathrm{attn}}$ or $\delta_l^{\mathrm{mlp}}$ at the branch output. This term is the ideal correction that branch-level compensation would return. 
The oracle result therefore gives an upper bound on what branch-level compensation can recover. The remaining gap after replacement comes from other quantized components and from error propagation through later blocks. Since the MLP-branch oracle recovers more of the gap, DEAC uses the first-order correction $c_l$ to approximate the MLP output error $\delta_l^{\mathrm{mlp}}(u_l)$.

We conduct this analysis on LLaMA-2-7B with OmniQuant W2A16. We randomly select ten layers for branch replacement and evaluate PPL recovery on 128 C4 validation samples with a maximum length of 256. Full selected blocks replaces both attention and MLP branches with their full-precision versions at the selected layers. Results are shown in Table~\ref{tab:oracle_branch_replacement}.

\begin{table}[t]
\centering

\small
\setlength{\tabcolsep}{3.0pt}
\begin{tabular*}{\columnwidth}{@{\extracolsep{\fill}}lcc@{}}
\toprule
Replacement setting & PPL $\downarrow$ & Recovery $\uparrow$ \\
\midrule
Full FP16 & 7.76 & 100.00\% \\
Raw W2A16 & 16.01 & 0.00\% \\
Full selected blocks & 12.90 & 37.70\% \\
Attention branch only & 15.01 & 12.11\% \\
MLP branch only & 13.65 & 28.64\% \\
\bottomrule
\end{tabular*}
\caption{Oracle branch replacement analysis.}
\label{tab:oracle_branch_replacement}
\end{table}

The MLP branch recovers a much larger portion of the quantization degradation than the attention branch under the same selected layers. The MLP-only oracle recovers $28.64\%$ of the PPL degradation, while the attention-only oracle recovers $12.11\%$. This result motivates DEAC to center compensation on the MLP branch. The MLP branch is built from gate, up, and down linear projections with simple channel-wise nonlinearities. As a result, output changes caused by quantization-induced weight perturbations can be locally approximated by a first-order expansion around the quantized activations. DEAC therefore uses first-order MLP compensation as the main path. For the attention branch, whose softmax normalization and token mixing make such direct numerical compensation less suitable, DEAC uses a trainable low-rank correction branch as an optional approximation.

\subsubsection{Attention-Side Branch Training Details}
\label{app:attention_branch_training}

We specify how this branch is trained and why it can be disabled without affecting the delayed MLP compensation path. At layer $l$, the branch predicts the low-rank input correction
\begin{equation}
e_l
=
A_l(h_l)
=
\gamma_l
V_l^{A} U_l^{A}
\operatorname{RMSNorm}(h_l),
\end{equation}
and forms the corrected MLP input $\tilde{u}_l=u_l+e_l$. During training, the full-precision model, the quantized model, the first-order MLP correction parameters, and the cross-layer mapping are frozen. Only the parameters of $A_l(\cdot)$ are updated on the calibration set $\mathcal{C}$.

The training objective combines final hidden-state matching, softened distribution matching, task supervision, and correction regularization:
\begin{equation}
\begin{aligned}
\mathcal{L}_{A}
=&\;
\lambda_h \|h_L^{A}-h_L^{\mathrm{fp}}\|_2^2
+
\lambda_{\mathrm{KL}} \mathcal{T}^2
\mathrm{KL}
\left(
p^{\mathrm{fp}}_{\mathcal{T}} \,\|\, p^{A}_{\mathcal{T}}
\right) \\
&+
\lambda_{\mathrm{CE}}
\mathrm{CE}(z^{A}, y)
+
\lambda_r \|e_l\|_2^2,
\end{aligned}
\end{equation}
where $h_L^{A}$ and $z^{A}$ are the final hidden state and logits with the attention-side correction, while $h_L^{\mathrm{fp}}$ and $z^{\mathrm{fp}}$ are their full-precision counterparts. The softened distributions are $p_{\mathcal{T}}^{A}=\mathrm{softmax}(z^{A}/\mathcal{T})$ and $p_{\mathcal{T}}^{\mathrm{fp}}=\mathrm{softmax}(z^{\mathrm{fp}}/\mathcal{T})$, where $\mathcal{T}$ is the distillation temperature. The target $y$ is the supervision label, and the $\lambda$ terms weight the four loss components.

This branch is not required by the delayed MLP correction path. At inference time, DEAC enables it only when the auxiliary device can return the input correction within the synchronous attention-to-MLP window. Otherwise, the branch is disabled and the model uses the delayed MLP correction alone.

\subsubsection{Layer Priority Estimation Details}
The scheduling module relies on layer priority scores to allocate limited auxiliary resources. We detail how the three priority signals are computed from calibration data. On the calibration set $\mathcal{C}$, the server first runs the quantized model and records the quantized block output:
\begin{equation}
h_{l+1}^{q}=B_l^{q}(h_l^{q}).
\end{equation}
It then computes the candidate first-order correction $c_l(x)$ from the fixed weight residuals and measures correction magnitude, prediction alignment, and propagation survival for layer-priority scoring.

The alignment term uses the gradient of the next-token loss at each block output:
\begin{equation}
\eta_l(x)
=
\frac{\partial \mathcal{L}_{\mathrm{CE}}(z^q,y)}
{\partial h_{l+1}^{q}} .
\end{equation}
This gradient is obtained from one backward pass and provides loss-sensitivity information for all candidate layers.

For propagation survival, let $\Phi_{l+1:L}^{q}(\cdot)$ denote the remaining quantized layers after block $l$. The server runs a paired forward probe:
\begin{equation}
\begin{aligned}
h_L^{q}
&=
\Phi_{l+1:L}^{q}(h_{l+1}^{q}), \\
\tilde h_L^{(l)}
&=
\Phi_{l+1:L}^{q}(h_{l+1}^{q}+c_l(x)).
\end{aligned}
\end{equation}
The difference between $\tilde h_L^{(l)}$ and $h_L^q$ estimates how much of the injected correction remains visible after later quantized blocks. This procedure avoids evaluating every candidate layer with a separate greedy validation run.

\begin{table*}[t]
\centering

\begingroup
\scriptsize
\setlength{\tabcolsep}{2.8pt}
\renewcommand{\arraystretch}{0.48}
\setlength{\aboverulesep}{0.06ex}
\setlength{\belowrulesep}{0.04ex}
\setlength{\cmidrulesep}{0.06ex}
\setlength{\heavyrulewidth}{0.065em}
\setlength{\lightrulewidth}{0.035em}
\setlength{\cmidrulewidth}{0.035em}

\begin{tabular*}{\textwidth}{@{\extracolsep{\fill}}llllcccccccc@{}}
\toprule
\multirow{2}{*}{Model}
& \multirow{2}{*}{Setting}
& \multirow{2}{*}{Quantizer}
& \multirow{2}{*}{Method}
& \multicolumn{2}{c}{PPL $\downarrow$}
& \multicolumn{6}{c}{Accuracy(\%) $\uparrow$} \\
\cmidrule(lr){5-6}\cmidrule(lr){7-12}
& & & & WikiText-2 & C4 & WG & PIQA & HS & ARC-C & ARC-E & Avg. \\
\midrule
\multirow{13}{*}{LLaMA-2-7B} & FP & -- & Full
& 5.03 & 6.48 & 67.40 & 77.75 & 55.22 & 38.80 & 70.18 & 61.87 \\
\cmidrule(lr){2-12}
& \multirow{6}{*}{W2A16} & \multirow{2}{*}{OmniQuant} & Raw
& 8.93 & 13.58 & 54.70 & 66.43 & 39.25 & 25.08 & 48.60 & 46.81 \\
& & & DEAC
& 6.54 & 9.34 & 59.83 & 74.16 & 47.39 & 32.11 & 61.93 & 55.08 \\
\cmidrule(lr){3-12}
& & \multirow{2}{*}{QuIP\#} & Raw
& 6.08 & 8.62 & 64.17 & 76.12 & 49.92 & 34.78 & 65.61 & 58.12 \\
& & & DEAC
& 5.57 & 7.52 & 64.33 & 76.77 & 51.68 & 35.45 & 67.54 & 59.15 \\
\cmidrule(lr){3-12}
& & \multirow{2}{*}{LeanQuant} & Raw
& 13.30 & 17.47 & 55.25 & 65.45 & 35.59 & 25.75 & 52.28 & 46.86 \\
& & & DEAC
& 7.02 & 8.63 & 61.01 & 75.30 & 49.01 & 36.45 & 71.23 & 58.60 \\
\cmidrule(lr){2-12}
& \multirow{6}{*}{W3A16} & \multirow{2}{*}{OmniQuant} & Raw
& 6.32 & 8.76 & 64.40 & 74.86 & 48.76 & 32.78 & 66.32 & 57.42 \\
& & & DEAC
& 5.59 & 7.19 & 66.30 & 77.04 & 52.39 & 35.45 & 66.84 & 59.60 \\
\cmidrule(lr){3-12}
& & \multirow{2}{*}{QuIP\#} & Raw
& 6.19 & 6.82 & 66.93 & 76.71 & 53.67 & 35.79 & 69.30 & 60.48 \\
& & & DEAC
& 6.04 & 6.59 & 66.69 & 76.82 & 54.18 & 38.13 & 70.88 & 61.34 \\
\cmidrule(lr){3-12}
& & \multirow{2}{*}{LeanQuant} & Raw
& 5.62 & 7.47 & 66.93 & 76.82 & 52.53 & 37.79 & 74.21 & 61.66 \\
& & & DEAC
& 5.30 & 6.88 & 65.04 & 77.53 & 54.34 & 39.46 & 74.74 & 62.22 \\
\midrule
\multirow{9}{*}{LLaMA-3-8B} & FP & -- & Full
& 5.52 & 8.17 & 73.09 & 79.65 & 59.15 & 48.83 & 80.35 & 68.21 \\
\cmidrule(lr){2-12}
& \multirow{4}{*}{W2A16} & \multirow{2}{*}{OmniQuant} & Raw
& 57.93 & 58.89 & 52.01 & 61.86 & 33.16 & 19.40 & 42.46 & 41.78 \\
& & & DEAC
& 12.82 & 17.85 & 58.64 & 72.09 & 44.36 & 30.77 & 67.72 & 54.72 \\
\cmidrule(lr){3-12}
& & \multirow{2}{*}{QuIP\#} & Raw
& 70.49 & 151.42 & 49.33 & 57.29 & 28.47 & 21.74 & 32.28 & 37.82 \\
& & & DEAC
& 13.88 & 19.83 & 57.77 & 71.27 & 41.88 & 31.10 & 66.32 & 53.67 \\
\cmidrule(lr){2-12}
& \multirow{4}{*}{W3A16} & \multirow{2}{*}{OmniQuant} & Raw
& 10.61 & 17.97 & 65.27 & 76.28 & 50.58 & 32.44 & 65.09 & 57.93 \\
& & & DEAC
& 6.69 & 10.46 & 68.75 & 78.45 & 55.38 & 45.82 & 79.82 & 65.64 \\
\cmidrule(lr){3-12}
& & \multirow{2}{*}{QuIP\#} & Raw
& 6.43 & 9.74 & 70.17 & 78.84 & 56.09 & 43.81 & 78.60 & 65.50 \\
& & & DEAC
& 6.02 & 8.98 & 70.88 & 79.65 & 57.44 & 47.49 & 80.00 & 67.09 \\
\midrule
\multirow{5}{*}{Qwen2.5-3B} & FP & -- & Full
& 7.18 & 12.87 & 66.54 & 77.58 & 53.32 & 41.47 & 76.49 & 63.08 \\
\cmidrule(lr){2-12}
& \multirow{2}{*}{W2A16} & \multirow{2}{*}{SignRoundV2} & Raw
& 15.57 & 23.98 & 53.91 & 68.39 & 38.42 & 28.09 & 63.51 & 50.46 \\
& & & DEAC
& 14.48 & 21.87 & 54.04 & 68.93 & 41.05 & 28.82 & 63.68 & 51.30 \\
\cmidrule(lr){2-12}
& \multirow{2}{*}{W3A16} & \multirow{2}{*}{SignRoundV2} & Raw
& 8.56 & 15.01 & 60.85 & 75.19 & 49.20 & 43.48 & 75.79 & 60.90 \\
& & & DEAC
& 8.18 & 13.93 & 63.46 & 76.71 & 50.72 & 42.47 & 76.84 & 62.04 \\
\midrule
\multirow{5}{*}{Qwen2.5-14B} & FP & -- & Full
& 4.70 & 9.98 & 71.19 & 80.96 & 62.11 & 51.84 & 81.40 & 69.50 \\
\cmidrule(lr){2-12}
& \multirow{2}{*}{W2A16} & \multirow{2}{*}{GPTQ} & Raw
& 183.30 & 108.62 & 50.51 & 53.65 & 27.14 & 20.07 & 29.12 & 36.10 \\
& & & DEAC
& 10.62 & 16.19 & 58.96 & 74.37 & 47.80 & 33.78 & 68.42 & 56.67 \\
\cmidrule(lr){2-12}
& \multirow{2}{*}{W3A16} & \multirow{2}{*}{GPTQ} & Raw
& 7.33 & 11.58 & 66.61 & 79.11 & 56.70 & 41.81 & 76.67 & 64.18 \\
& & & DEAC
& 6.08 & 10.55 & 71.59 & 80.09 & 59.87 & 44.82 & 81.58 & 67.59 \\
\midrule
\multirow{5}{*}{Mistral-7B} & FP & -- & Full
& 4.90 & 8.00 & 71.82 & 79.76 & 59.08 & 48.83 & 79.65 & 67.83 \\
\cmidrule(lr){2-12}
& \multirow{2}{*}{W2A16} & \multirow{2}{*}{GPTQ} & Raw
& 1535.56 & 1891.77 & 48.15 & 54.62 & 26.83 & 23.75 & 27.54 & 36.18 \\
& & & DEAC
& 14.12 & 17.96 & 54.22 & 69.42 & 38.88 & 24.41 & 57.19 & 48.82 \\
\cmidrule(lr){2-12}
& \multirow{2}{*}{W3A16} & \multirow{2}{*}{GPTQ} & Raw
& 6.48 & 10.20 & 67.01 & 77.31 & 55.48 & 41.47 & 74.04 & 63.06 \\
& & & DEAC
& 5.38 & 8.65 & 69.61 & 78.89 & 57.51 & 45.82 & 76.32 & 65.63 \\
\bottomrule
\end{tabular*}
\caption{Full main results on language modeling and zero-shot tasks. Accuracy is reported in percentage. DEAC denotes DEAC with RQ4 and keep ratio $1.0$.}
\label{tab:full_main_results}
\endgroup
\end{table*}

\begin{table*}[t]
\centering

\begingroup
\scriptsize
\setlength{\tabcolsep}{2.8pt}
\renewcommand{\arraystretch}{0.48}
\setlength{\aboverulesep}{0.06ex}
\setlength{\belowrulesep}{0.04ex}
\setlength{\cmidrulesep}{0.06ex}
\setlength{\heavyrulewidth}{0.065em}
\setlength{\lightrulewidth}{0.035em}
\setlength{\cmidrulewidth}{0.035em}
\begin{tabular*}{\textwidth}{@{\extracolsep{\fill}}lllcccccc@{}}
\toprule
Model & Quantizer & Method
& WikiText-2 $\downarrow$ & C4 $\downarrow$ & Avg. Acc.(\%) $\uparrow$
& WT2 Recovery $\uparrow$ & C4 Recovery $\uparrow$ & Acc. $\Delta$ $\uparrow$ \\
\midrule
\multirow{15}{*}{LLaMA-2-7B}
& \multirow{5}{*}{OmniQuant}
& Quantized & 6.32 & 8.76 & 57.42 & 0.00 & 0.00 & 0.00 \\
& & RILQ & 6.24 & 8.68 & \underline{58.23} & 6.84 & 3.18 & \underline{0.81} \\
& & QERA & \underline{5.79} & \underline{7.81} & 58.10 & \underline{41.53} & \underline{41.64} & 0.68 \\
& & QwT & $8.59{\times}10^3$ & 486.23 & 54.70 & $-6.66{\times}10^5$ & $-2.10{\times}10^4$ & -2.72 \\
& & DEAC & \textbf{5.59} & \textbf{7.19} & \textbf{59.60} & \textbf{57.15} & \textbf{68.96} & \textbf{2.18} \\
\cmidrule(lr){2-9}
& \multirow{5}{*}{QuIP\#}
& Quantized & 6.19 & 6.82 & 60.48 & 0.00 & 0.00 & 0.00 \\
& & RILQ & \textbf{5.34} & \underline{6.92} & \underline{60.33} & \textbf{73.73} & \underline{-29.80} & \underline{-0.15} \\
& & QERA & $4.54{\times}10^3$ & $3.89{\times}10^3$ & 35.78 & $-3.92{\times}10^5$ & $-1.14{\times}10^6$ & -24.70 \\
& & QwT & NaN & $1.14{\times}10^3$ & 35.90 & NaN & $-3.34{\times}10^5$ & -24.58 \\
& & DEAC & \underline{6.04} & \textbf{6.59} & \textbf{61.34} & \underline{13.23} & \textbf{68.08} & \textbf{0.86} \\
\cmidrule(lr){2-9}
& \multirow{5}{*}{LeanQuant}
& Quantized & 5.62 & 7.47 & 61.66 & 0.00 & 0.00 & 0.00 \\
& & RILQ & \underline{5.51} & 7.35 & \textbf{62.37} & \underline{18.80} & 12.04 & \textbf{0.71} \\
& & QERA & 5.51 & \underline{7.25} & 59.43 & 18.33 & \underline{22.13} & -2.23 \\
& & QwT & 12.82 & 16.83 & 51.18 & $-1.23{\times}10^3$ & -945.71 & -10.48 \\
& & DEAC & \textbf{5.30} & \textbf{6.88} & \underline{62.22} & \textbf{54.65} & \textbf{60.07} & \underline{0.56} \\
\midrule
\multirow{10}{*}{LLaMA-3-8B}
& \multirow{5}{*}{OmniQuant}
& Quantized & 10.61 & 17.97 & 57.93 & 0.00 & 0.00 & 0.00 \\
& & RILQ & \underline{7.31} & \underline{11.96} & \underline{64.00} & \underline{64.94} & \underline{61.27} & \underline{6.07} \\
& & QERA & 7.40 & 12.34 & 61.58 & 63.13 & 57.43 & 3.65 \\
& & QwT & 10.97 & 19.35 & 58.01 & -6.98 & -14.11 & 0.08 \\
& & DEAC & \textbf{6.69} & \textbf{10.46} & \textbf{65.64} & \textbf{77.13} & \textbf{76.57} & \textbf{7.71} \\
\cmidrule(lr){2-9}
& \multirow{5}{*}{QuIP\#}
& Quantized & 6.43 & 9.74 & 65.50 & 0.00 & 0.00 & 0.00 \\
& & RILQ & \underline{6.41} & \underline{9.56} & \underline{65.50} & \underline{2.56} & \underline{11.95} & \underline{0.00} \\
& & QERA & 6.64 & 10.00 & 65.30 & -22.94 & -16.58 & -0.20 \\
& & QwT & 113.55 & 178.09 & 41.88 & $-1.18{\times}10^4$ & $-1.07{\times}10^4$ & -23.62 \\
& & DEAC & \textbf{6.02} & \textbf{8.98} & \textbf{67.09} & \textbf{44.92} & \textbf{48.20} & \textbf{1.59} \\
\midrule
\multirow{5}{*}{Qwen2.5-3B}
& \multirow{5}{*}{SignRoundV2}
& Quantized & 8.56 & 15.01 & 60.90 & 0.00 & 0.00 & 0.00 \\
& & RILQ & \underline{8.47} & \underline{14.87} & \underline{61.91} & \underline{6.23} & \underline{6.68} & \underline{1.01} \\
& & QERA & 9.54 & 16.96 & 61.08 & -71.34 & -91.26 & 0.18 \\
& & QwT & 25.90 & 43.36 & 39.72 & $-1.26{\times}10^3$ & $-1.33{\times}10^3$ & -21.18 \\
& & DEAC & \textbf{8.18} & \textbf{13.93} & \textbf{62.04} & \textbf{27.62} & \textbf{50.52} & \textbf{1.14} \\
\midrule
\multirow{5}{*}{Qwen2.5-14B}
& \multirow{5}{*}{GPTQ}
& Quantized & 7.33 & 11.58 & 64.18 & 0.00 & 0.00 & 0.00 \\
& & RILQ & 7.06 & \underline{11.12} & 65.49 & 10.04 & \underline{28.75} & 1.31 \\
& & QERA & \underline{6.41} & 11.22 & \underline{66.19} & \underline{35.00} & 22.78 & \underline{2.01} \\
& & QwT & 81.50 & 83.70 & 36.70 & $-2.82{\times}10^3$ & $-4.51{\times}10^3$ & -27.48 \\
& & DEAC & \textbf{6.08} & \textbf{10.55} & \textbf{67.59} & \textbf{47.45} & \textbf{64.44} & \textbf{3.41} \\
\midrule
\multirow{5}{*}{Mistral-7B}
& \multirow{5}{*}{GPTQ}
& Quantized & 6.48 & 10.20 & 63.06 & 0.00 & 0.00 & 0.00 \\
& & RILQ & 5.82 & \underline{8.97} & 64.02 & 41.93 & \underline{55.89} & 0.96 \\
& & QERA & \underline{5.62} & 9.02 & \underline{64.05} & \underline{54.29} & 53.53 & \underline{0.99} \\
& & QwT & 6.20 & 11.51 & 63.19 & 17.32 & -59.59 & 0.13 \\
& & DEAC & \textbf{5.38} & \textbf{8.65} & \textbf{65.63} & \textbf{69.60} & \textbf{70.58} & \textbf{2.57} \\
\bottomrule
\end{tabular*}
\caption{Full performance comparison with compensation baselines under W3A16 quantization. Best and second-best results in each quantization setting are bolded and underlined, respectively.}
\label{tab:full_baseline_performance_w3a16}

\endgroup
\end{table*}

\subsubsection{Correction Delay Selection Details}

The scheduling module uses delay compatibility to choose when a correction should be injected. We define the calibration target used to score each feasible delay.
For each candidate pair $(l,k)$, the server runs two calibration paths through quantized blocks $l+1,\ldots,l+k$. The synchronous teacher path injects $c_l(x)$ immediately after block $l$, while the raw path omits this correction. Their resulting hidden states at the later injection point are denoted by $h_{l+k+1}^{\mathrm{sync}}(x)$ and $h_{l+k+1}^{\mathrm{raw}}(x)$, respectively.

The target correction at the later injection point is
\begin{equation}
t_{l,k}(x)
=
h_{l+k+1}^{\mathrm{sync}}(x)
-
h_{l+k+1}^{\mathrm{raw}}(x).
\end{equation}
This target represents the local effect that the delayed correction should reproduce. The delay compatibility score is
\begin{equation}
v_{l,k}
=
\mathbb{E}_{x\sim\mathcal{C}}
\left[
\frac{
\left\langle c_l(x), t_{l,k}(x)\right\rangle
}{
\|c_l(x)\|_2 \|t_{l,k}(x)\|_2+\epsilon
}
\right].
\end{equation}
A larger $v_{l,k}$ indicates that the correction direction better matches the target effect at the delayed injection point.

\subsubsection{Cross-Layer Mapping Training Details}

Cross-layer mapping adapts a correction to the later layer where it is actually injected. We give the training objective used for this mapping in this part.
After the schedule is fixed, the server trains the delay mappings for all feasible delays in a single run while keeping the full-precision model, the quantized model, and the first-order corrections fixed. Each mini-batch samples one feasible delay $k$ and updates the shared low-rank factors $U_l^T$ and $V_l^T$ together with the corresponding delay-specific parameters $\beta_{l,k}$, $\gamma_{l,k}$, and $b_{l,k}$.

For a correction from layer $l$, the local loss is computed at the delayed injection layer $l+k$. It makes the hidden state after delayed mapping close to the hidden state produced by the synchronous teacher path:
\begin{equation}
\mathcal{L}_{\mathrm{loc}}
=
\mathbb{E}_{x\sim\mathcal{C}}
\left[
\left\|
h_{l+k+1}^{\mathrm{map}}(x)
-
h_{l+k+1}^{\mathrm{sync}}(x)
\right\|_2^2
\right],
\end{equation}
where $x$ is a calibration sample drawn from $\mathcal{C}$, $h_{l+k+1}^{\mathrm{map}}(x)$ is the hidden state after injecting the mapped correction at the delayed point, and $h_{l+k+1}^{\mathrm{sync}}(x)$ is produced by injecting the original correction immediately after layer $l$ and forwarding it to the same point. This joint training yields the delay mappings $\{T_{l,k}\}_{k\in\mathcal{F}_l}$, where $\mathcal{F}_l$ is the feasible delay set for layer $l$, without training a separate mapping network for each delay.
The complete mapping objective is
\begin{equation}
\begin{aligned}
\mathcal{L}_{T}
=&\;
\lambda_{\mathrm{loc}}\mathcal{L}_{\mathrm{loc}}
+
\lambda_h
\|h_L^{\mathrm{map}}-h_L^{\mathrm{fp}}\|_2^2 \\
&+
\lambda_{\mathrm{KL}}\mathcal{T}^2
\mathrm{KL}
\left(
p_{\mathcal{T}}^{\mathrm{fp}}
\,\|\, 
p_{\mathcal{T}}^{\mathrm{map}}
\right) \\
&+
\lambda_{\mathrm{CE}}
\mathrm{CE}(z^{\mathrm{map}},y)
+
\lambda_a
\|T_{l,k}(c_l)-\beta_{l,k}c_l\|_2^2 ,
\end{aligned}
\end{equation}
where $L$ is the final layer, and $h_L^{\mathrm{map}}$ and $h_L^{\mathrm{fp}}$ are the final hidden states of the mapped and full-precision paths, respectively. The softened distributions are $p_{\mathcal{T}}^{\xi}=\mathrm{softmax}(z^{\xi}/\mathcal{T})$ for $\xi\in\{\mathrm{fp},\mathrm{map}\}$, where $z^{\xi}$ denotes the corresponding final logits and $\mathcal{T}$ is the distillation temperature. The supervision target is denoted by $y$. The $\lambda$ terms are weighting coefficients, while $\beta_{l,k}$ is jointly optimized with the other mapping parameters under $\mathcal{L}_T$.

\subsection{Experimental Protocol Details}

The following protocol details specify how recovery scores and training objectives are computed. They include the metric definition, optimizer settings, loss weights, and simulation constants used by the experiments.

\subsubsection{Evaluation Metric Details}

The experiments report recovery to make PPL changes comparable across different model--quantizer settings.
For lower-is-better metrics such as perplexity, recovery measures the fraction of quantization degradation recovered by compensation:
\begin{equation}
\mathrm{Recovery}
=
\frac{M_{\mathrm{raw}}-M_{\mathrm{comp}}}
{M_{\mathrm{raw}}-M_{\mathrm{fp}}}
\times 100\% ,
\end{equation}
where $M_{\mathrm{fp}}$, $M_{\mathrm{raw}}$, and $M_{\mathrm{comp}}$ denote the full-precision, raw quantized, and compensated results, respectively. For zero-shot accuracy, we report the absolute improvement over the raw quantized model.

\subsubsection{Implementation Hyperparameters}

This subsection lists the training and simulation hyperparameters used by the supplementary experiments.
The cross-layer mapping is optimized with AdamW using learning rate $10^{-4}$ and no weight decay. Its loss weights are $\lambda_{\mathrm{loc}}=0.5$, $\lambda_h=0.5$, $\lambda_{\mathrm{KL}}=1.0$, $\lambda_{\mathrm{CE}}=0.1$, and $\lambda_a=10^{-3}$. The attention-side branch is optimized with AdamW using learning rate $5\times10^{-5}$ and weight decay $10^{-4}$, with $\lambda_h=0.5$, $\lambda_{\mathrm{KL}}=1.0$, $\lambda_{\mathrm{CE}}=0.1$, and $\lambda_r=10^{-4}$. Both modules use temperature $\mathcal{T}=2.0$ for softened distribution matching.

In the eight-device delay assignment experiment, two devices provide
delay-$1$ slots, three provide delay-$2$ slots, and three provide
delay-$3$ slots, giving $C_1=2$, $C_2=3$, and $C_3=3$. Each device
provides one slot and is assigned to at most one compensated layer.
The communication feasibility analysis uses the LLaMA-2-7B OmniQuant
W2A16 setting and a local timing simulation using A800 measurements.

\begin{table*}[t]
\centering

\begingroup
\scriptsize
\setlength{\tabcolsep}{2.8pt}
\renewcommand{\arraystretch}{0.48}
\setlength{\aboverulesep}{0.06ex}
\setlength{\belowrulesep}{0.04ex}
\setlength{\cmidrulesep}{0.06ex}
\setlength{\heavyrulewidth}{0.065em}
\setlength{\lightrulewidth}{0.035em}
\setlength{\cmidrulewidth}{0.035em}
\begin{tabular*}{\textwidth}{@{\extracolsep{\fill}}lllcccccc@{}}
\toprule
Model & Quantizer & Method
& WikiText-2 $\downarrow$ & C4 $\downarrow$ & Avg. Acc. $\uparrow$
& WT2 Recovery $\uparrow$ & C4 Recovery $\uparrow$ & Acc. $\Delta$ $\uparrow$ \\
\midrule
\multirow{15}{*}{LLaMA-2-7B}
& \multirow{5}{*}{OmniQuant}
& Quantized & 8.93 & 13.58 & 46.81 & 0.00 & 0.00 & 0.00 \\
& & RILQ & \underline{8.32} & \underline{12.60} & \underline{50.95} & \underline{15.69} & \underline{13.81} & \underline{4.14} \\
& & QERA & 8.60 & 13.29 & 49.00 & 8.43 & 4.10 & 2.19 \\
& & QwT & 20.46 & 21.09 & 45.57 & -296.45 & -105.73 & -1.24 \\
& & DEAC & \textbf{6.54} & \textbf{9.34} & \textbf{55.08} & \textbf{61.32} & \textbf{59.69} & \textbf{8.27} \\
\cmidrule(lr){2-9}
& \multirow{5}{*}{QuIP\#}
& Quantized & 6.08 & 8.62 & 58.12 & 0.00 & 0.00 & 0.00 \\
& & RILQ & \underline{6.13} & \underline{8.42} & \underline{57.63} & \underline{-4.91} & \underline{9.34} & \underline{-0.49} \\
& & QERA & $4.67{\times}10^3$ & $3.42{\times}10^3$ & 35.56 & $-4.47{\times}10^5$ & $-1.59{\times}10^5$ & -22.56 \\
& & QwT & $6.77{\times}10^3$ & $5.61{\times}10^3$ & 35.93 & $-6.48{\times}10^5$ & $-2.61{\times}10^5$ & -22.19 \\
& & DEAC & \textbf{5.57} & \textbf{7.52} & \textbf{59.15} & \textbf{49.09} & \textbf{51.43} & \textbf{1.03} \\
\cmidrule(lr){2-9}
& \multirow{5}{*}{LeanQuant}
& Quantized & 13.30 & 17.47 & 46.86 & 0.00 & 0.00 & 0.00 \\
& & RILQ & \underline{7.94} & \underline{10.53} & \underline{55.11} & \underline{64.87} & \underline{63.17} & \underline{8.25} \\
& & QERA & 9.52 & 13.02 & 51.62 & 45.72 & 40.50 & 4.76 \\
& & QwT & $2.69{\times}10^4$ & $2.72{\times}10^4$ & 34.53 & $-3.25{\times}10^5$ & $-2.47{\times}10^5$ & -12.33 \\
& & DEAC & \textbf{7.02} & \textbf{8.63} & \textbf{58.60} & \textbf{75.94} & \textbf{80.46} & \textbf{11.74} \\
\midrule
\multirow{10}{*}{LLaMA-3-8B}
& \multirow{5}{*}{OmniQuant}
& Quantized & 57.93 & 58.89 & 41.78 & 0.00 & 0.00 & 0.00 \\
& & RILQ & \underline{15.19} & \underline{22.53} & \underline{51.65} & \underline{81.56} & \underline{71.69} & \underline{9.87} \\
& & QERA & 68.07 & 90.47 & 40.35 & -19.35 & -62.25 & -1.43 \\
& & QwT & $1.00{\times}10^6$ & $3.11{\times}10^5$ & 35.81 & $-1.91{\times}10^6$ & $-6.14{\times}10^5$ & -5.97 \\
& & DEAC & \textbf{12.82} & \textbf{17.85} & \textbf{54.72} & \textbf{86.07} & \textbf{80.91} & \textbf{12.94} \\
\cmidrule(lr){2-9}
& \multirow{5}{*}{QuIP\#}
& Quantized & 70.49 & 151.42 & 37.82 & 0.00 & 0.00 & 0.00 \\
& & RILQ & \textbf{13.59} & \underline{23.74} & \underline{50.85} & \textbf{87.59} & \underline{89.13} & \underline{13.03} \\
& & QERA & 65.94 & 151.31 & 37.43 & 7.00 & 0.07 & -0.39 \\
& & QwT & $5.15{\times}10^3$ & $5.40{\times}10^3$ & 35.48 & $-7.83{\times}10^3$ & $-3.67{\times}10^3$ & -2.34 \\
& & DEAC & \underline{13.88} & \textbf{19.83} & \textbf{53.67} & \underline{87.14} & \textbf{91.86} & \textbf{15.85} \\
\midrule
\multirow{5}{*}{Qwen2.5-3B}
& \multirow{5}{*}{SignRoundV2}
& Quantized & 15.57 & 23.98 & 50.46 & 0.00 & 0.00 & 0.00 \\
& & RILQ & \textbf{13.50} & \textbf{21.28} & \textbf{52.87} & \textbf{24.61} & \textbf{24.31} & \textbf{2.41} \\
& & QERA & 19.68 & 32.85 & 50.92 & -48.94 & -79.85 & 0.46 \\
& & QwT & 83.92 & 105.49 & 41.92 & -814.67 & -733.99 & -8.54 \\
& & DEAC & \underline{14.48} & \underline{21.87} & \underline{51.30} & \underline{12.97} & \underline{19.00} & \underline{0.84} \\
\midrule
\multirow{5}{*}{Qwen2.5-14B}
& \multirow{5}{*}{GPTQ}
& Quantized & 183.30 & 108.62 & 36.10 & 0.00 & 0.00 & 0.00 \\
& & RILQ & \underline{19.03} & \underline{21.98} & \underline{47.85} & \underline{91.98} & \underline{87.84} & \underline{11.75} \\
& & QERA & 78.91 & 68.46 & 37.12 & 58.45 & 40.71 & 1.02 \\
& & QwT & $2.84{\times}10^6$ & $1.50{\times}10^6$ & 35.14 & $-1.59{\times}10^6$ & $-1.52{\times}10^6$ & -0.96 \\
& & DEAC & \textbf{10.62} & \textbf{16.19} & \textbf{56.67} & \textbf{96.68} & \textbf{93.71} & \textbf{20.57} \\
\midrule
\multirow{5}{*}{Mistral-7B}
& \multirow{5}{*}{GPTQ}
& Quantized & 1535.56 & 1891.77 & 36.18 & 0.00 & 0.00 & 0.00 \\
& & RILQ & \underline{27.90} & \underline{27.53} & \underline{47.11} & \underline{98.50} & \underline{98.96} & \underline{10.93} \\
& & QERA & 143.68 & 145.18 & 36.76 & 90.93 & 92.72 & 0.58 \\
& & QwT & $2.57{\times}10^3$ & $1.71{\times}10^3$ & 36.54 & -67.33 & 9.67 & 0.36 \\
& & DEAC & \textbf{14.12} & \textbf{17.96} & \textbf{48.82} & \textbf{99.40} & \textbf{99.47} & \textbf{12.64} \\
\bottomrule
\end{tabular*}
\caption{Full performance comparison with compensation baselines under W2A16 quantization. Best and second-best results in each quantization setting are bolded and underlined, respectively.}
\label{tab:full_baseline_performance_w2a16}
\endgroup
\end{table*}

\subsection{Complete Experimental Results}

The complete results expand the compact experimental tables into full performance matrices. They report all evaluated model--quantizer settings and the complete comparison with compensation baselines.

\subsubsection{Full Main Results}

Table~\ref{tab:full_main_results} expands the representative result table to all evaluated model--quantizer settings. It uses the same calibration split, evaluation datasets, and default DEAC configuration, so the comparison isolates the effect of auxiliary compensation.

The full matrix shows that DEAC consistently improves the raw quantized model across W2A16 and W3A16 settings. The gains are largest when quantization causes severe degradation, such as Qwen2.5-14B with GPTQ and Mistral-7B with GPTQ under W2A16, but they remain visible in milder W3A16 settings. 

\subsubsection{Full Baseline Comparison}

Tables~\ref{tab:full_baseline_performance_w2a16} and~\ref{tab:full_baseline_performance_w3a16} provide the complete baseline matrices with recovery scores. These tables complement the compact baseline table by showing both absolute performance and the fraction of quantization damage recovered by each compensation method.

The W2A16 results in Table~\ref{tab:full_baseline_performance_w2a16} show that DEAC is especially effective when the raw quantized model is heavily damaged. DEAC ranks first in $13$ of $16$ PPL entries and first in $7$ of $8$ average-accuracy entries. The large negative recovery values of QERA and QwT in several rows indicate that direct low-rank or transformation-based compensation can become unstable under difficult low-bit settings.

The W3A16 results in Table~\ref{tab:full_baseline_performance_w3a16} show a milder but similar trend. DEAC obtains the best C4 PPL in all listed settings and the best average accuracy in most settings. In the LLaMA-2-7B LeanQuant case, RILQ gives slightly higher average accuracy, but DEAC still gives the best WikiText-2 and C4 PPL. This suggests that DEAC remains competitive after the quantized backbone becomes less degraded.

\subsubsection{Comparison with Higher-Bit Local Inference}
\label{sec:higher_bit_local}

A local W3A16 model needs no auxiliary device and can achieve lower perplexity than W2A16 with DEAC, but its weights occupy more memory on the main device. On Qwen2.5-14B with GPTQ, we vary the number of layers quantized to 2 and 3 bits. We measure how much main-device memory local inference needs to match W2A16 with DEAC in PPL.

Starting from W2A16, we upgrade each of the $48$ decoder layers individually. We rank the layers by the resulting decrease in next-token loss on $32$ C4 calibration samples. We then upgrade layers in this order, eight at a time, and measure PPL on WikiText-2 and C4. For both local inference and DEAC, we report peak main-device GPU memory when generating $128$ tokens from a $512$-token prompt. The DEAC corrections run on the auxiliary device.

\begin{figure}[t]
    \centering
    \includegraphics[width=\linewidth]{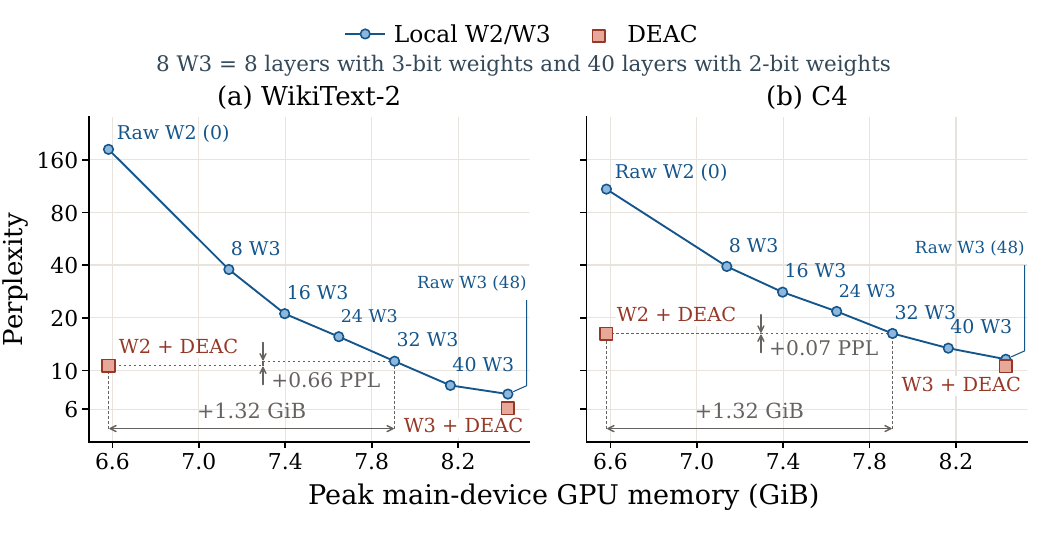}
    \caption{Local mixed precision vs. DEAC (Qwen2.5-14B).}
    \label{fig:mixed_precision_pareto}
\end{figure}

Figure~\ref{fig:mixed_precision_pareto} shows that W2A16 with DEAC uses $16.75\%$ less peak GPU memory on the main device than the local model with $32$ layers upgraded to 3 bits, while achieving lower perplexity on both datasets. Upgrading $40$ of the $48$ layers yields the first tested local model with lower perplexity than W2A16 with DEAC on both datasets. If the main device can run W2A16 but lacks the memory to upgrade $40$ layers to 3 bits, DEAC can improve the model’s performance through auxiliary correction while keeping its local weights at 2 bits. Once the full W3A16 model fits, it outperforms W2A16 with DEAC even without assistance. DEAC can then improve this stronger model by correcting the quantization error that remains at 3 bits.

We also measured DEAC's overhead on the main device. In our simulation, enabling DEAC added less than $0.1$~MiB to peak main-device GPU memory at either bit-width. Main-GPU busy time per decoded token increased by $2.13\%$ over local W2A16 and $0.33\%$ over local W3A16. Compared with local W3A16, W2A16 with DEAC used $56.6\%$ less energy per token on the main GPU. Overall, DEAC improves model quality with little additional memory or computation on the main device.

\subsection{Additional Ablations}

The additional ablations test whether the compact ablation findings remain consistent under complementary views. They examine whether PPL improvements transfer to zero-shot accuracy, and whether layer budget and delay assignment affect performance under limited auxiliary capacity.

\subsubsection{Zero-Shot Accuracy Ablations}

\begin{figure}[t]
\centering
\begin{subfigure}[t]{0.48\columnwidth}
    \centering
    \includegraphics[width=\linewidth]{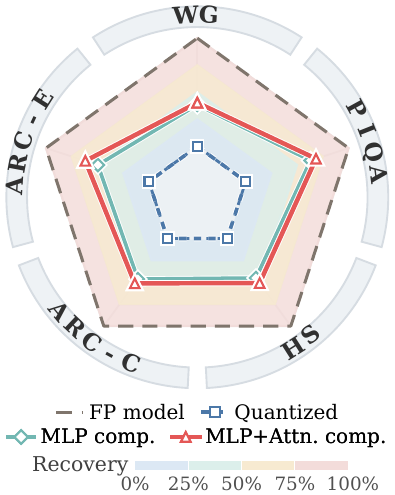}
    \caption{Compensation module.}
    \label{fig:ablation_accuracy_radar}
\end{subfigure}
\hfill
\begin{subfigure}[t]{0.48\columnwidth}
    \centering
    \includegraphics[width=\linewidth]{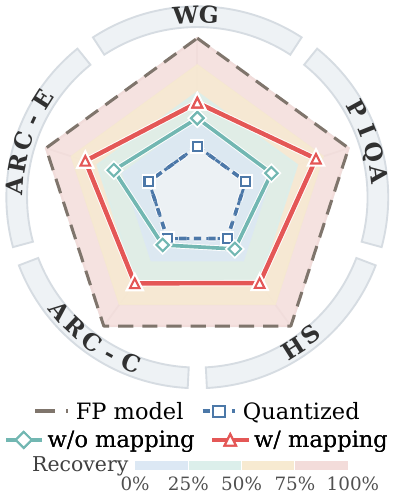}
    \caption{Cross-layer mapping.}
    \label{fig:mapping_accuracy_radar}
\end{subfigure}
\caption{Zero-shot accuracy ablation results.}
\label{fig:ablation_radar_combined}
\end{figure}

Figure~\ref{fig:ablation_radar_combined} complements the PPL ablations with per-task zero-shot accuracy. The goal is to check whether the language-modeling gains come with broad task-level improvements rather than improvements on only one aggregate metric.

Each axis normalizes task accuracy between the raw quantized model at $0\%$ Recovery and the full-precision model at $100\%$ Recovery. Figure~\ref{fig:ablation_accuracy_radar} shows that MLP correction recovers accuracy across all five tasks, while the optional attention-side correction further increases average accuracy from $54.07\%$ to $55.08\%$. Figure~\ref{fig:mapping_accuracy_radar} shows a broader recovery area with learned cross-layer mapping, which increases average accuracy from $50.10\%$ to $55.08\%$. These results confirm that the two components improve task-level accuracy rather than only PPL.

\subsubsection{Layer Budget and Delay Selection Ablations}

\begin{figure}[t]
\centering
\begin{subfigure}[t]{0.495\linewidth}
\centering
\includegraphics[width=\linewidth]{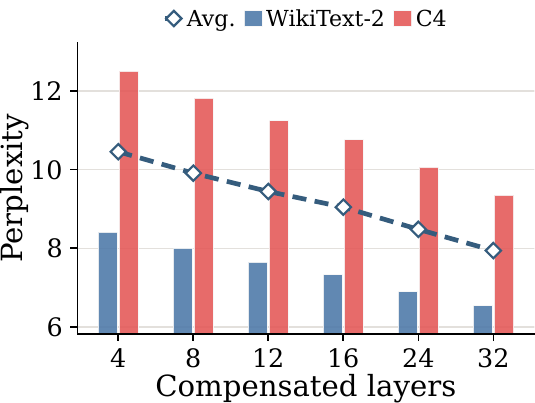}
\caption{Perplexity}
\label{fig:layer_budget_ppl}
\end{subfigure}
\hfill
\begin{subfigure}[t]{0.495\linewidth}
\centering
\includegraphics[width=\linewidth]{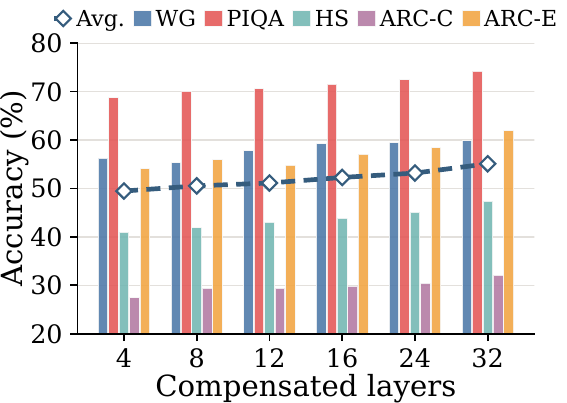}
\caption{Average accuracy}
\label{fig:layer_budget_acc}
\end{subfigure}
\caption{Effect of the number of compensated layers. Perplexity and average accuracy are shown separately to avoid mixing metrics with opposite directions.}
\label{fig:layer_budget_ablation}
\end{figure}

Figure~\ref{fig:layer_budget_ablation} and Table~\ref{tab:ablation_delay_selection} provide complementary scheduling ablations. They test whether compensating more layers helps and whether delay assignment improves performance across devices with different capacities.

Figure~\ref{fig:layer_budget_ablation} shows that increasing the layer budget from $K=4$ to $K=32$ consistently improves PPL and average accuracy. The improvement is gradual rather than abrupt, indicating that useful quantization-error compensation is distributed across multiple layers. This supports the scheduling design, where DEAC selects a set of high-value layers instead of relying on a single correction point.

\begin{table}[t]
\centering
\small
\begin{tabular*}{\columnwidth}{@{\extracolsep{\fill}}lccc@{}}
\toprule
Delay strategy & WikiText-2 $\downarrow$ & C4 $\downarrow$ & Avg. Acc. $\uparrow$ \\
\midrule
DEAC selection  & 8.03 & 11.93 & 50.33 \\
Random selection  & 8.06 & 11.98 & 49.88 \\
All delay 1 & 7.98 & 11.83 & 50.30 \\
All delay 2 & 8.03 & 11.98 & 49.83 \\
All delay 3 & 8.09 & 12.17 & 49.53 \\
\bottomrule
\end{tabular*}
\caption{Ablation of correction delay selection with eight auxiliary devices.}
\label{tab:ablation_delay_selection}
\end{table}

In Table~\ref{tab:ablation_delay_selection}, DEAC and random assignment use the same eight auxiliary devices, with two slots for delay~1, three for delay~2, and three for delay~3. All delay 1 instead assumes that all eight corrections can return after one layer, although only two devices can meet that deadline. It is an optimistic reference with the capacity constraint removed, not a feasible schedule. All delay 2 likewise exceeds the available capacity. DEAC outperforms random assignment under the stated limits and nearly matches All delay 1, with WikiText-2 PPL only $0.05$ higher and average accuracy within $0.03$ percentage points.

\subsection{Communication Feasibility Details}

The communication details specify the local simulation setting and return-time calculation used for feasibility analysis. They also examine the optional attention-side branch and the sensitivity of delayed MLP correction to link quality.

\subsubsection{Communication Simulation Details}

\begin{figure}[!h]
\centering
\includegraphics[width=\linewidth]{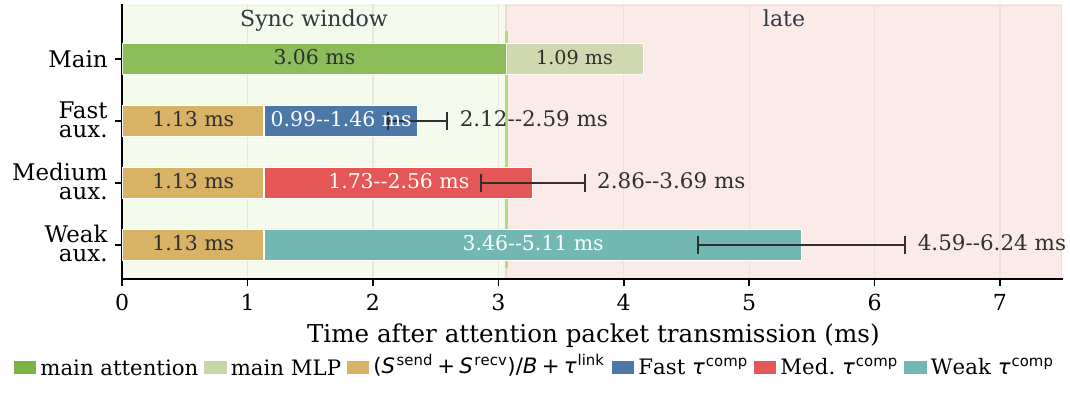}
\caption{Runtime timeline of the optional attention-side correction under the local timing simulation.}
\label{fig:required_delay_timeline_attn}
\end{figure}

\begin{figure}[!h]
\centering
\includegraphics[width=\linewidth]{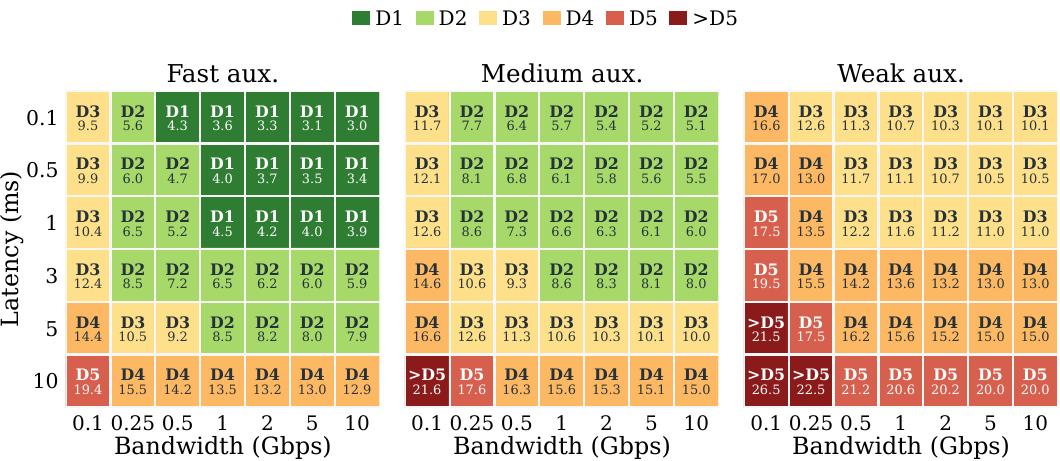}
\caption{Sensitivity of delayed MLP correction feasibility to link bandwidth and latency.}
\label{fig:comm_sensitivity_heatmap}
\end{figure}

Table~\ref{tab:delay_simulation_setting}, Figure~\ref{fig:required_delay_timeline_attn}, and Figure~\ref{fig:comm_sensitivity_heatmap} give the communication details behind the feasibility analysis. The simulation uses the same delayed MLP payload as the communication-overhead table and varies auxiliary compute speed, link bandwidth, and fixed link latency.

\begin{table}[t]
\centering

\small
\setlength{\tabcolsep}{3pt}
\begin{tabular*}{\linewidth}{@{\extracolsep{\fill}}lcclc@{}}
\toprule
\multicolumn{3}{c}{Device setting} & \multicolumn{2}{c}{Communication setting} \\
\cmidrule(lr){1-3}\cmidrule(lr){4-5}
Device & Bandwidth & Slowdown & Item & Value \\
\midrule
NVIDIA A800 & 2000 GB/s & $1.00{\times}$ & Link bandwidth & 1 Gbps \\
Main device & 350 GB/s & $5.71{\times}$ & Link latency & 1.00 ms \\
Fast aux. & 350 GB/s & $5.71{\times}$ & Payload transfer & 0.66 ms \\
Medium aux. & 200 GB/s & $10.00{\times}$ & Comm. time & 1.66 ms \\
Weak aux. & 100 GB/s & $20.00{\times}$ & \multicolumn{2}{c}{--} \\
\bottomrule
\end{tabular*}
\caption{Communication delay simulation settings.}
\label{tab:delay_simulation_setting}
\end{table}

Table~\ref{tab:delay_simulation_setting} defines the local timing setup used for the communication study. The main device and auxiliary devices are simulated by scaling memory bandwidth relative to the A800 measurement, while the link configuration determines the transfer and fixed-latency terms. This setting makes the return-time calculation explicit and reproducible.

For each delayed MLP correction, the simulated return time is
\begin{equation}
\tau^{\mathrm{return}}
=
\frac{S^{\mathrm{send}}+S^{\mathrm{recv}}}{B}
+
\tau^{\mathrm{comp}}
+
\tau^{\mathrm{link}},
\end{equation}
where $S^{\mathrm{send}}+S^{\mathrm{recv}}=80.50$ KiB is the delayed MLP payload, $B$ is link bandwidth, $\tau^{\mathrm{comp}}$ is the auxiliary computation time, and $\tau^{\mathrm{link}}$ is fixed link latency. With $B=1$ Gbps and $\tau^{\mathrm{link}}=1$ ms, the transfer and link terms sum to $1.66$ ms.

Figure~\ref{fig:required_delay_timeline_attn} analyzes the optional attention-side branch, which is stricter because it must return within the main attention window. Fast auxiliaries meet this window with a return time of $2.12$--$2.59$ ms, while medium and weak auxiliaries can exceed it. We therefore use the attention-side branch only as an optional refinement and rely on the delayed MLP branch as the main compensation path.

Figure~\ref{fig:comm_sensitivity_heatmap} shows how feasibility changes as link bandwidth varies from $0.1$ to $10$ Gbps and fixed link latency varies from $0.1$ to $10$ ms. Each cell reports the earliest feasible injection delay, with D1--D5 denoting delayed windows, $>$D5 denoting returns later than delay 5, and the number indicating the estimated return time in milliseconds.

The heatmap shows that higher bandwidth and lower latency move the feasible return point toward earlier delays, while low-bandwidth and high-latency links require later injection. This trend supports the design choice of scheduling delay rather than assuming same-layer or fixed-delay compensation. It also explains why DEAC keeps the quantized forward path non-blocking when auxiliary resources cannot return a correction early enough.

We also estimated the average traffic per compensated layer during generation. For LLaMA-2-7B at $20$ tokens per second with all channels retained, MLP correction alone generates $13.19$~Mbps of bidirectional payload traffic per layer. Enabling attention-side correction raises this to $15.81$~Mbps. Under the link conditions in Figure~\ref{fig:comm_sensitivity_heatmap}, average traffic from a single compensated layer is not the bottleneck. At a practical generation rate such as the $20$ tokens per second considered here, the tighter constraint is whether each correction can be computed and returned before its scheduled injection point.

\subsubsection{Robustness to Missing Corrections}
\label{app:missing_corrections}

When a correction misses its injection window, DEAC skips it and the main device continues inference. We evaluate the effect of missing corrections by dropping correction vectors at random.

We use LLaMA-2-7B with OmniQuant W2A16 and the configuration of Table~\ref{tab:full_main_results}. For each token and layer, we independently drop the attention-side and mapped MLP corrections with probability $p$. We neither retrain the model nor rescale the remaining corrections. Later layers receive the resulting hidden states.

\begin{table}[t]
\centering
\small
\begingroup
\footnotesize
\setlength{\tabcolsep}{3pt}
\begin{tabular*}{\columnwidth}{@{\extracolsep{\fill}}lccc@{}}
\toprule
Drop rate (\%) & WikiText-2 $\downarrow$ & C4 $\downarrow$ & Avg. Acc. $\uparrow$ \\
\midrule
0 (DEAC) & 6.54 & 9.34 & 55.08 \\
\addlinespace[2pt]
5 & 6.60 & 9.49 & 53.95 \\
10 & 6.67 & 9.63 & 53.45 \\
30 & 6.98 & 10.28 & 51.73 \\
50 & 7.37 & 10.99 & 50.22 \\
\addlinespace[2pt]
100 (Raw) & 8.93 & 13.58 & 46.81 \\
\bottomrule
\end{tabular*}
\endgroup
\caption{Effect of missing corrections on LLaMA-2-7B with OmniQuant W2A16.}
\label{tab:missing_corrections}
\end{table}

Table~\ref{tab:missing_corrections} shows a gradual degradation in performance as an increasing fraction of corrections is dropped. Even when half of the corrections are missing, DEAC maintains a $3.4$-percentage-point advantage in average accuracy over the raw quantized model while achieving lower PPL on both datasets. Dropping all corrections reduces DEAC to standalone quantized inference. In practice, a correction that arrives after its scheduled injection point is equivalent to a dropped correction in this experiment. The scheduler selects the injection point, and $T_{l,k}$ maps the correction to that point. DEAC therefore buffers early corrections and skips late ones. Consequently, network delay fluctuations may reduce the fraction of corrections successfully applied without compromising the validity of the mapping. This design allows DEAC to benefit from timely corrections while ensuring that inference on the main device can proceed without waiting for them.

\end{document}